\documentclass{article} 
\usepackage{iclr2027_conference,times}

\usepackage{hyperref}
\usepackage{url}

\usepackage[utf8]{inputenc} 
\usepackage[T1]{fontenc}    
\usepackage{hyperref}       
\usepackage{url}            
\usepackage{booktabs}       
\usepackage{amsfonts}       
\usepackage{nicefrac}       
\usepackage{microtype}      
\usepackage{xcolor}         

\usepackage{lipsum}
\usepackage{xspace}
\usepackage{multirow}
\usepackage{amsmath}
\usepackage{mathtools}
\usepackage{amsthm}
\usepackage{paralist}
\usepackage{subcaption}
\usepackage{wrapfig}
\usepackage{algorithm}
\usepackage{algpseudocode}
\usepackage{bm}
\usepackage{placeins}

\theoremstyle{plain}
\newtheorem{theorem}{Theorem}

\newtheorem{corollary}{Corollary}
\theoremstyle{definition}
\newtheorem{definition}{Definition}

\theoremstyle{remark}

\title{Encode to Decode: Scalable Knowledge Graph Foundation Models from Embedding Models}

\author{Jaejun Lee \\
School of Computing\\
KAIST\\
Daejeon, South Korea \\
\texttt{jjlee98@kaist.ac.kr} \\
\And
Joyce Jiyoung Whang\thanks{corresponding author} \\
Department of AI Computing \\
KAIST \\
Daejeon, South Korea \\
\texttt{jjwhang@kaist.ac.kr} \\
}

\newcommand{\mat}[1]{\boldsymbol{#1}}
\renewcommand{\vec}[1]{{\bf{#1}}}

\newcommand{\RR}{\mathbb{R}}
\providecommand{\mE}{\ensuremath{\mat{E}}}

\providecommand{\va}{\ensuremath{\vec{a}}}
\providecommand{\vc}{\ensuremath{\vec{c}}}
\providecommand{\vg}{\ensuremath{\vec{g}}}
\providecommand{\vm}{\ensuremath{\vec{m}}}
\providecommand{\vo}{\ensuremath{\vec{o}}}
\providecommand{\vp}{\ensuremath{\vec{p}}}

\providecommand{\vs}{\ensuremath{\vec{s}}}
\providecommand{\vu}{\ensuremath{\vec{u}}}

\providecommand{\vw}{\ensuremath{\vec{w}}}
\providecommand{\vx}{\ensuremath{\vec{x}}}
\providecommand{\vy}{\ensuremath{\vec{y}}}
\providecommand{\vz}{\ensuremath{\vec{z}}}

\providecommand{\hvm}{\ensuremath{\widehat{\vec{m}}}}

\newcommand{\set}[1]{\mathcal{#1}}

\providecommand{\sF}{\ensuremath{\set{F}}}
\providecommand{\sG}{\ensuremath{\set{G}}}
\providecommand{\sN}{\ensuremath{\set{N}}}
\providecommand{\sO}{\ensuremath{\set{O}}}
\providecommand{\sQ}{\ensuremath{\set{Q}}}
\providecommand{\sR}{\ensuremath{\set{R}}}
\providecommand{\sS}{\ensuremath{\set{S}}}
\providecommand{\sT}{\ensuremath{\set{T}}}
\providecommand{\sU}{\ensuremath{\set{U}}}
\providecommand{\sV}{\ensuremath{\set{V}}}

\newcommand{\mrr}[0]{\textup{MRR}\xspace}
\newcommand{\hten}[0]{\textup{Hit10}\space}
\newcommand{\hone}[0]{\textup{Hit1}\space}

\newcommand{\ours}[0]{\textsc{Muze}\xspace}

\newcommand{\refac}[0]{\textsc{ReFactor GNNs}\xspace}

\newcommand{\maypl}[0]{\textsc{MAYPL}\xspace}

\newcommand{\ultra}[0]{\textsc{Ultra}\xspace}
\newcommand{\trix}[0]{\textsc{TRIX}\xspace}
\newcommand{\motif}[0]{\textsc{Motif}\xspace}
\newcommand{\flock}[0]{\textsc{Flock}\xspace}

\newcommand{\transe}[0]{\textsc{TransE}\xspace}
\newcommand{\distmult}[0]{\textsc{DistMult}\xspace}

\iclrfinalcopy
\AddToHook{cmd/maketitle/after}{\lhead{Preprint}}

\begin{document}

\maketitle

\begin{abstract}
Knowledge Graph Foundation Models (KGFMs) have emerged to enable zero-shot generalization to unseen knowledge graphs (KGs). However, existing KGFMs typically incur a significant computational overhead by executing message passing over the entire KG for every single query. We introduce \ours, a scalable KGFM whose encoder constructs query-independent entity and relation embeddings from random initialization through recursive message passing. At each layer, \ours computes messages using the gradients of a Knowledge Graph Embedding (KGE) scoring function and aggregates them to update entity and relation representations. The link prediction decoder directly applies the same scoring function to the resulting embeddings to rank candidates for each query. This principled coupling unifies KGE-based decoding and message-passing-based encoding by incorporating the KGE scoring function into the encoder’s recursive computation. Crucially, since KGE scoring functions operate directly on query-independent embeddings, \ours encodes each KG once and reuses the resulting embeddings across queries, thereby substantially reducing inference time. We theoretically prove that, on a finite set of KGs, \ours can recover arbitrary target embeddings and serve as a fully expressive encoder for KG tasks solvable via entity and relation embeddings. Experiments show that \ours is 11x faster than the fastest baseline and over 1389x faster than the most accurate baseline, all while delivering comparable or superior accuracy.
\end{abstract}


\section{Introduction}

\begin{wrapfigure}{r}{0.36\textwidth}
\centering
\vspace{-10pt}
\includegraphics[width=\linewidth]{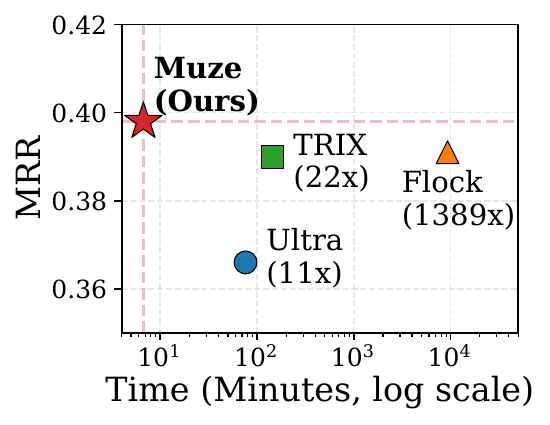}
\caption{\mrr and inference time of \ours vs. baselines for zero-shot entity prediction on 54 KGs.}
\label{fig:cmp}
\vspace{-10pt}
\end{wrapfigure}

Knowledge graphs (KGs) represent human knowledge in the form of triplets $(s,p,o)$, where $s$ is a head entity, $p$ is a relation, and $o$ is a tail entity. To represent entities and relations in continuous vector spaces, KG Embedding (KGE) methods~\citep{kgesurv} optimize embeddings using their scoring functions. While effective for knowledge representations, KGE methods are limited to transductive inference, i.e., they cannot generalize to entities and relations unseen during training without retraining from scratch. Recently, KG Foundation Models (KGFMs)~\citep{ultra, flock, kgicl} have been proposed to enable zero-shot inference across diverse KGs. These models focus on KG completion, the task of inferring a missing element in an incomplete triplet called a query, and adopt a query-conditional modeling approach. For example, methods such as \ultra~\citep{ultra} and \trix~\citep{trix} cast KG completion as a structural pattern recognition problem conditioned on a query and solve it via query-specific message passing over the relation and entity graphs. However, such query-dependent approaches require processing the entire KG for each prediction, leading to significant computational bottlenecks and inference latency.

In this paper, we propose a fundamentally different approach that replaces the prevailing query-specific approach taken by all existing KGFMs~\citep{ultra,flock,kgicl,motif,trix} with a highly efficient, query-agnostic embedding computation. We introduce \ours, a recursive \textbf{M}essage passing framework for f\textbf{U}lly expressive KG encoding and scalable \textbf{Z}ero-shot KG transfer via \textbf{E}ncode-to-decode. Starting from randomly initialized entity and relation representations, \ours recursively aggregates messages derived from the gradients of a KGE scoring function to update the representations. The link prediction decoder applies the same KGE scoring function to the resulting embeddings to rank candidate entities or relations. This shared use of the KGE scoring function provides a principled bridge between KGE-based decoding and message-passing-based encoding, where the gradient-based messages guide the computed embeddings to align with the scoring function. Crucially, since the scoring function operates directly on the computed embeddings, \ours encodes each KG once and reuses the embeddings across queries.


This architectural shift drastically reduces inference overhead. Unlike existing KGFMs that typically incur an $\sO(|\sQ||\sT|)$ computational complexity for inference on a KG, where $\sQ$ and $\sT$ denote the sets of queries and triplets, respectively, \ours requires only a one-time offline computation of $\sO(|\sT|)$ to pre-compute the embeddings. Subsequent queries are evaluated in $\sO(|\sQ|(|\sV|+|\sR|))$ time via a scoring function, where $|\sV|$ and $|\sR|$ denote the number of entities and relations, respectively. As a result, \ours accelerates inference by over 11$\times$ without sacrificing accuracy (Figure~\ref{fig:cmp}). Furthermore, our theoretical analysis shows that, over any finite collection of KGs, \ours is a fully expressive encoder for tasks that can be solved using entity and relation embeddings, enabled by its random initialization and representation updates. Our contributions are summarized as follows:
\begin{compactitem}
\item We propose \ours, the first query-agnostic KGFM that couples KGE-based decoding with message-passing-based encoding to recursively compute entity and relation representations. Our codes are available at \url{https://github.com/bdi-lab/Muze}.
\item We prove that \ours can approximate any target KG embeddings on a finite set of KGs, establishing it as a fully expressive encoder for KG tasks solvable via embeddings.
\item \ours accelerates inference by over 11x compared to the fastest baseline and 1389x compared to the most accurate baseline, resolving the latency bottlenecks of existing KGFMs.
\item Unlike existing KGFMs that require separate pre-training for entity and relation prediction, \ours handles both tasks with a single pre-trained model, while achieving comparable or state-of-the-art performance in zero-shot and finetuned inference across these tasks.

\end{compactitem}

\section{Related Work}

\paragraph{Knowledge Graph Embedding} KGE methods map KGs into continuous vector spaces using specific scoring functions, optimizing representations to maximize the scores of positive triplets over negative ones~\citep{house, golde}. Translational methods~\citep{transr,transh, transe, rotate} and semantic matching methods~\citep{distmult, complex, analogy, simple} are two representative KGE approaches. A major strength of KGE models is their highly efficient $\mathcal{O}(|\sV|+|\sR|)$ inference complexity per query, requiring only a simple dot product or distance calculation. However, these models learn fixed embeddings tied to the training KG's entity and relation sets, and thus cannot perform inference on new KGs. \ours leverages this efficient decoding structure while replacing fixed KG-specific embeddings with representations computed by a shared message-passing encoder, enabling zero-shot transfer to unseen KGs while retaining efficient KGE-based decoding.


\paragraph{Query-Specific Models in KGs} Query-specific models require a complete encoding-decoding process for each individual query. These models were originally introduced to tackle inductive inference scenarios involving unseen entities~\citep{grail}. For example, query-specific message passing methods~\citep{nbf, redgnn} perform per-query message passing on the KG to predict the score of each entity for a given query. KGFMs such as \ultra~\citep{ultra}, \trix~\citep{trix}, and \motif~\citep{motif} extend query-specific message passing by constructing relation graphs to capture structural patterns of relations in KGs. KG-ICL~\citep{kgicl} uses candidate-specific subgraphs as prompts, while \flock~\citep{flock} encodes query-dependent random walk sequences. Despite their zero-shot capabilities, they share a critical computational bottleneck due to the encoding-decoding process over the entire KG for \textit{each} query.

\paragraph{Query-Agnostic Message Passing in KGs} Methods such as R-GCN~\citep{rgcn} and CompGCN~\citep{compgcn} generate query-agnostic representations but are strictly transductive, requiring retraining for unseen entities or relations. \refac~\citep{refac} handle new entities by unrolling the update steps of \distmult~\citep{distmult}, but it relies on the learned relation embeddings and is thus incapable of zero-shot transfer to KGs with unseen relations. For scenarios where both entities and relations are unseen during training, models such as InGram~\citep{ingram} and \maypl~\citep{maypl} perform query-agnostic message passing over relation graphs or hyper-relational KGs, respectively. However, these methods implicitly assume a shared structural distribution between the training and inference KGs, limiting their zero-shot generalization to arbitrary, out-of-distribution KGs. Unlike these methods, \ours derives messages from the gradients of the KGE scoring function used for prediction, utilizing the decoding function as the basis for recursively constructing entity and relation representations.

\section{Preliminaries}
\label{sec:prelim}

Given a KG denoted by $G=(\sV, \sR, \sT)$, where $\sV$ is the set of entities, $\sR$ is the set of relations, and $\sT\subseteq\sV\times\sR\times\sV$ is the set of triplets, KG completion is defined as follows, where $(s,p,o)\in\sT$.

\begin{definition}[KG Completion]
KG completion is the task of predicting missing triplets in a given incomplete KG $G=(\sV, \sR, \sT)$ via entity or relation prediction. Entity prediction is to predict a missing head or tail entity, represented as $(?, p, o)$ or $(s, p, ?)$, while relation prediction aims to identify a missing relation, denoted as $(s, ?, o)$.
\end{definition}

\paragraph{KGE Methods} A KGE method is designed to represent entities and relations as $d$-dimensional vectors, where $\mE\in\RR^{d\times(|\sV|+|\sR|)}$ denotes the embedding vector matrix. To measure the plausibility of triplets, these methods define a scoring function $f$ and optimize the entity and relation embeddings by maximizing the scores of valid triplets while minimizing those of negative samples. For example, \transe~\citep{transe} defines its scoring function as $f(\vs,\vp,\vo)=-\|\vs+\vp-\vo\|_2$, and \distmult~\citep{distmult} defines $f(\vs,\vp,\vo)=\langle\vs \odot \vp, \vo\rangle$, where $\vs, \vp, \vo$ denote the embedding vectors of $s$, $p$, and $o$, respectively. To train KGE methods, various loss functions, such as cross-entropy loss~\citep{nthree} and negative log-likelihood loss~\citep{rotate}, are utilized. To derive the gradient-based messages used by \ours, we adopt the negative log-likelihood loss with negative sampling, a widely adopted loss in KG completion~\citep{nbf, ultra}:
\begin{equation}
\label{eq:loss}
L_{\mE}(s,p,o) = - \log\big(\sigma(f(\vs,\vp,\vo))\big) - \frac{1}{n}\sum_{i=1}^n \log \big( 1-\sigma(f(\vs'_i,\vp'_i,\vo'_i)) \big),
\end{equation}
where $n$ is the number of negative samples per positive triplet, $(s'_i,p'_i,o'_i)$ is the $i$-th negative sample for the positive triplet $(s,p,o)$, and $\sigma(\cdot)$ is the sigmoid function.

\section{\ours: A Scalable KG Foundation Model via Encode to Decode}

\label{sec:ours}

\begin{figure}[t]
\centering
\includegraphics[width=\linewidth]{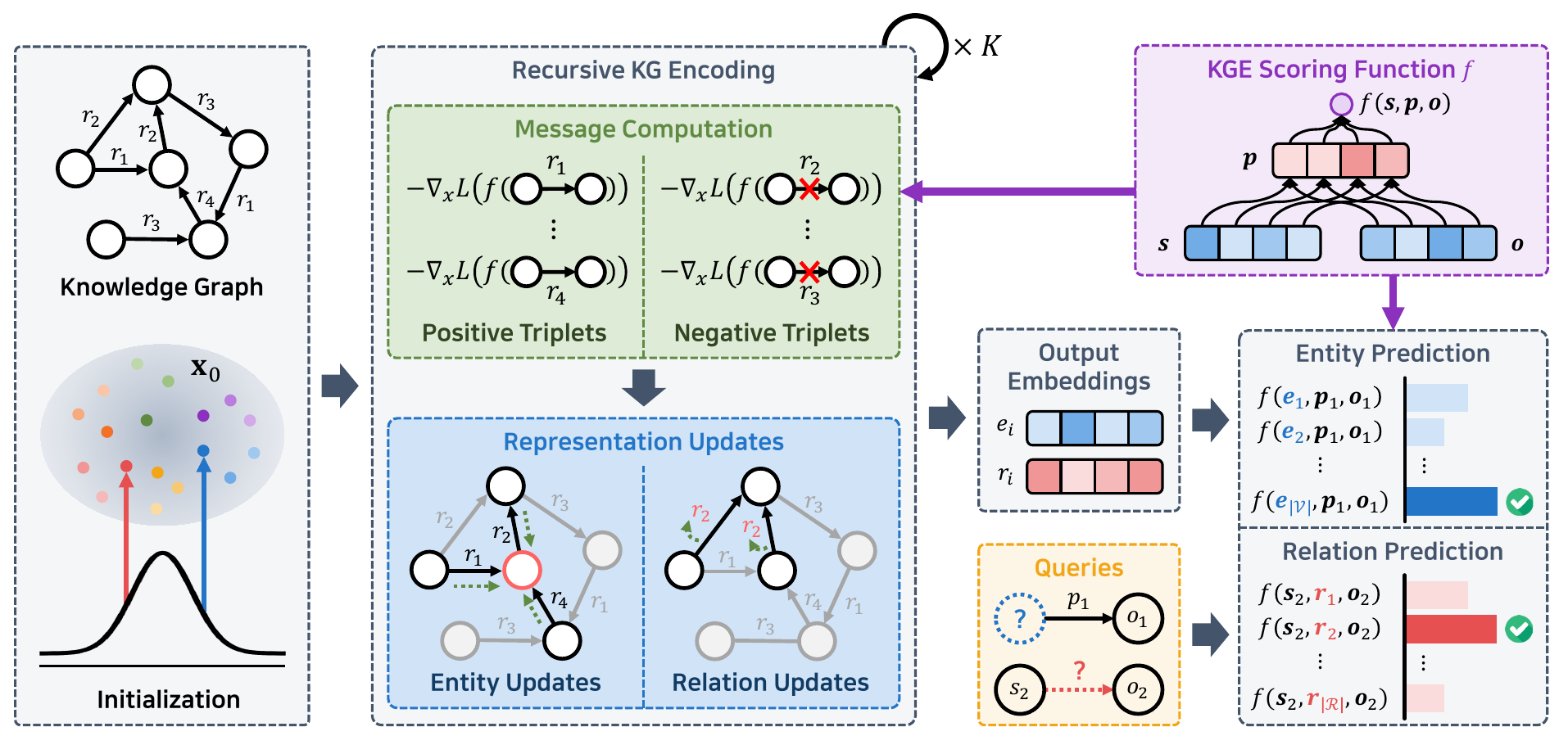}
\caption{Overview of \ours. Starting from randomly initialized entity and relation representations, \ours recursively constructs their embeddings through gradient-based message passing over the KG. The KGE scoring function $f$ induces messages during encoding and serves as the link prediction decoder. The embeddings are computed once for a KG and reused across queries.}
\label{fig:overview}
\end{figure}

We propose \ours, a recursive message passing framework that couples message-passing-based encoding with KGE-based decoding by using gradients of a KGE scoring function as messages and the scoring function itself as the link prediction decoder. Figure~\ref{fig:overview} provides an overview of \ours. Starting from randomly initialized representations of entities and relations, each layer of \ours computes and aggregates messages derived from the gradients of $f$ for positive and negative triplets and updates the entity and relation representations. The messages align the representations with $f$ by guiding them toward higher scores for positive triplets and lower scores for negative triplets. \ours recursively applies the same message passing functions with shared parameters for $K$ layers to produce the final query-independent embeddings. The decoder then applies $f$ to these embeddings to score candidate entities or relations. Since $f$ only requires the query-independent embeddings to score candidates, \ours encodes each KG once and reuses the resulting embeddings across queries. This provides a significant scalability advantage over existing KGFMs, empirically verified in Section~\ref{subsec:scale}.


\subsection{Recursive KG Encoding}
\label{subsec:enc}

\ours encodes a KG by repeatedly applying the same message passing functions with shared parameters across layers to the entity and relation representations. At each layer, for each positive triplet and its sampled negative triplets, \ours computes a loss from the scores produced by the KGE scoring function $f$ and uses its gradients with respect to the representations of the entities and the relation involved in the triplet as messages. These messages are aggregated to update the entity and relation representations. The negative samples provide contrasting signals for representation updates. Repeating this process for $K$ layers yields the final entity and relation embeddings.

\paragraph{Computing Messages From a KGE Scoring Function} Let $\mE_{t-1}$ denote the entity and relation representations output by layer $t-1$, where $\mE_{0}$ is sampled from a standard normal distribution. For an entity or a relation $x$, let $\sN(x)$ denote the set of positive triplets containing $x$, and let $\sN'_t(x)$ denote the negative samples involving $x$. Using the loss defined in Equation~\ref{eq:loss}, its gradient at layer $t$ with respect to the representation of $x$ can be decomposed as:
\begin{align}
\vg_{x,t}^+&=-\sum_{(s,p,o)\in\sN(x)}\sigma(-f(\vs_{t-1},\vp_{t-1},\vo_{t-1}))\nabla_x f(\vs_{t-1},\vp_{t-1},\vo_{t-1})\\
\vg_{x,t}^-&=\frac{1}{n}\!\sum_{(s',p',o')\in{\sN'_t(x)}}\sigma(f(\vs'_{t-1}, \vp'_{t-1},\vo'_{t-1}))\nabla_x f(\vs'_{t-1},\vp'_{t-1},\vo'_{t-1})
\end{align}
where $\vg_{x,t}^+$ is the sum of gradients from positive triplets, and $\vg_{x,t}^-$ is the sum of gradients from negative samples. We then define the aggregated message as the negative of the gradient $\va_{x,t}=-(\vg_{x,t}^++\vg_{x,t}^-)$. By taking the negative loss gradient to form the message, positive triplets guide the representations toward higher scores, while negative triplets guide them toward lower scores. Thus, using $f$ during encoding guides the representations to align with it, naturally allowing $f$ to serve as the decoder.


\paragraph{Representation Update}
\ours utilizes the aggregated message $\va_{x,t}$ to update the representations of entities and relations. Instead of directly utilizing $\va_{x,t}$, we maintain running statistics of the aggregated messages across layers, inspired by the moment statistics used in adaptive optimizers such as AdamW~\citep{adamw}. Starting from $\vm_{x,0}=\bm{0}$ and $v_{x,0}=0$, we compute 
\begin{equation}
\vm_{x,t}=\widetilde{\beta}_1\vm_{x,t-1}+(1-\widetilde{\beta}_1)\va_{x,t},\qquad v_{x,t}=\widetilde{\beta}_2v_{x,t-1}+(1-\widetilde{\beta}_2)\frac{\|\va_{x,t}\|_2^2}{d},
\end{equation}
where $\widetilde{\beta}_1,\widetilde{\beta}_2\in(0,1)$ are learnable scalars. $\vm_{x,t}\in\RR^d$ accumulates the messages to $x$ across layers, whereas $v_{x,t}\in\RR$ tracks their overall magnitude. We apply bias correction to obtain $\hvm_{x,t}=\frac{\vm_{x,t}}{1-\widetilde{\beta}_1^t}$ and $\widehat{v}_{x,t}=\frac{v_{x,t}}{1-\widetilde{\beta}_2^t}$, and normalize the accumulated message as $\widetilde{\vm}_{x,t}=\frac{\hvm_{x,t}}{\sqrt{\widehat{v}_{x,t}}+\epsilon}$.
Since $\widehat{v}_{x,t}$ is a scalar, the normalization preserves the direction of the accumulated message.

To update the current representation $\vx_{t-1}$ of $x$, \ours first adaptively scales the normalized message using $\text{MLP}_{\text{scale}}$ and then applies a gated residual refinement through $\text{MLP}_{\text{upd}}$, gated by $\text{MLP}_{\text{gate}}$:
\begin{align}
\vu_{x,t}
&=(1-\widetilde{\lambda})\vx_{t-1}
+\eta_t\widetilde{\alpha}
\sigma\!\left(\text{MLP}_{\text{scale}}[\vx_{t-1},\widetilde{\vm}_{x,t}]\right)
\odot\widetilde{\vm}_{x,t},\label{eq:upd}\\
\vz_{x,t}
&=\text{MLP}_{\text{upd}}(\vu_{x,t}), \qquad
\vx_t=\vu_{x,t}
+\eta_t\widetilde{\gamma}
\sigma\!\left(\text{MLP}_{\text{gate}}[\vu_{x,t},\vz_{x,t}]\right)
\odot\vz_{x,t}.
\end{align}
Here, $\eta_t\in\RR^+\cup\{0\}$ is a layer-wise decay factor, $\widetilde{\alpha},\widetilde{\gamma}\in\RR^+$ are learnable scalars that control the scales of the message and residual updates, respectively, and $\widetilde{\lambda}\in[0,1]$ is a learnable representation-decay factor. The dimension-wise scaling and gating functions adaptively control the contributions of the normalized message and nonlinear residual transformation. Repeating this procedure for $K$ layers produces the final entity and relation embeddings $\mE_K$.

\subsection{KGE-Based Decoding}
\label{subsec:decoding}

Given the final embeddings $\mE_K$, \ours directly applies $f$ to perform link prediction. For a query $(?,p,o)$ with a candidate entity $c$, \ours computes $f(\vc,\vp,\vo)$. Similarly, it computes $f(\vs,\vp,\vc)$ for an entity candidate $c$ given $(s,p,?)$, and $f(\vs,\vc,\vo)$ for a relation candidate $c$ given $(s,?,o)$, where all representations are taken from $\mE_K$. Candidate entities or relations are ranked according to these scores. This shared use of $f$ directly couples message-passing-based encoding with KGE-based decoding. Since $f$ only requires the computed entity and relation embeddings $\mE_K$, \ours encodes each KG once to obtain $\mE_K$ and shares $\mE_K$ across all link prediction queries.

\subsection{Implementation Details of \ours}
In our implementation, we apply an adaptive version of RMSNorm~\citep{rmsn} to the intermediate representations before computing the triplet scores. Gradients are computed with respect to these normalized representations, and we apply the chain rule to derive the gradient updates for the unscaled embeddings. To ensure the magnitude of updates remains stable and consistent across KGs of varying densities and sizes, we normalize the message of each triplet by the square root of the sum of squared messages along each dimension. We employ a parameterized variation of \distmult as our scoring function, incorporating additional terms to effectively model anti-symmetric relationships: $f(\vs,\vp,\vo)=(\langle\vw_1,\vs\odot\vp\odot\vo\rangle+\langle\vw_2,\vs\odot\vp\rangle+\langle\vw_3,\vs\odot\vo\rangle+\langle\vw_4,\vp\odot\vo\rangle)/\sqrt{d}$, where $\vw_1, \vw_2, \vw_3$, and $\vw_4$ are learnable $d$-dimensional vectors. During training, we optimize \ours using the cross-entropy loss. To reduce the impact of random initializations, we perform Monte Carlo sampling with 32 samples during inference. Further implementation details are provided in Appendix~\ref{app:impl}.

\section{Theoretical Analysis of \ours}\label{sec:thm}

We theoretically prove that \ours is a universal encoder for downstream tasks on KGs that can be solved via entity and relation embeddings, e.g., KG completion. We also analyze the computational complexity of \ours compared to other message passing-based KGFMs.

\subsection{Universal Encoder for KG tasks}
\label{subsec:univ}

Existing KGFMs are link predictors designed only for the KG completion task and do not produce embeddings agnostic to KG completion queries; thus, they cannot be directly applied to other tasks on KGs such as entity alignment~\citep{eafm}. However, since \ours outputs embeddings, it can be applied to tasks that can be solved by utilizing entity or relation embeddings. In Theorem~\ref{thm:univ_emb}, we show that for a finite set of KGs $\sG$ whose entity and relation embeddings are initialized via standard normal sampling, a single parameter configuration of \ours can approximate any target embeddings for all KGs in $\sG$.

\begin{theorem}[Universal KG Encoder]
\label{thm:univ_emb}
Let $\sG$ be a finite set of KGs. For each $G\in\sG$, let $\mE_G^*$ denote arbitrary target embeddings of its entities and relations. Given a set of distinguishable random initializations for the entities and relations in each $G$, and an error tolerance $\epsilon_\text{err} > 0$, there exists a single parameter configuration of \ours, such that for every $G \in \sG$, the final output embeddings $\mE_{G}$ satisfy $\|\mE_{G} - \mE^*_G\|_F < \epsilon_\text{err}$.
\end{theorem}

Note that the distinguishability assumption is satisfied almost surely by \ours's initialization scheme, which samples entity and relation embeddings from a standard normal distribution. Theorem~\ref{thm:univ_emb} then follows directly from the universal approximation theorem for MLPs~\citep{uat}. Specifically, because the given initial random embeddings are uniquely distinguishable, there exists a well-defined continuous mapping from these initial states to the target embeddings $\mE^*_G$. Then, $\text{MLP}_\text{upd}$ in \ours can approximate this continuous mapping to an arbitrary precision. Subsequently, Corollary~\ref{cor:univ_task} demonstrates that combining this capability with a fully expressive decoder guarantees universal approximation for task-specific functions. The proofs of Theorem~\ref{thm:univ_emb} and Corollary~\ref{cor:univ_task} are in Appendix~\ref{app:prf}.

\begin{corollary}[Universal Approximation for Task-specific Functions]
\label{cor:univ_task}
Let a decoder be fully expressive if, for any ground-truth function of a given KG task, there exists a set of embeddings that exactly reconstructs the function, e.g., SimplE~\citep{simple} or ComplEx~\citep{complex} for KG completion. Then, for any distinguishable random initializations of embeddings, there exists a single parameter configuration of \ours combined with a continuous and fully expressive decoder that can approximate any task-specific function to an arbitrary degree of accuracy $\epsilon_\text{err} > 0$, across all KGs in $\sG$.
\end{corollary}

Since Theorem~\ref{thm:univ_emb} guarantees that \ours can approximate any target embeddings $\mE^*_G$, the composition of \ours and a fully expressive decoder can approximate any task-specific function. In contrast to most prior KGFMs~\citep{ultra, trix, motif} with bounded expressivity, we theoretically establish the full expressivity of \ours. Note that our theoretical results are not intended to guarantee zero-shot transfer of \ours to unseen KGs; we evaluate this empirically.


%

\subsection{Complexity Analysis}

The inference complexity of \ours is decoupled into a one-time KG encoding and per-query processing. Assuming $|\sV|\gg|\sR|$, the encoding takes $\sO(Kd((n+1)|\sT|+|\sV|d))$. Once embeddings are computed, processing a query set $\sQ$ requires only $\sO(|\sQ||\sV|d)$. In contrast, existing message passing KGFMs~\citep{ultra,trix,motif} must re-encode the entire KG for every query, taking $\sO(K|\sQ|(|\sT|d+|\sV|d^2))$. By reducing the per-query cost to merely $\sO(|\sV|d)$, \ours achieves a remarkable computational efficiency, which translates to an 11$\times$ empirical speedup over the fastest baseline, as shown in Section~\ref{subsec:scale}.

\section{Experimental Results}\label{sec:exp}
Following the standard evaluation protocol for KGFMs~\citep{ultra}, we pre-train \ours on three KGs, FB15k-237~\citep{fb}, WN18RR~\citep{wn}, and CoDEx-M~\citep{codex}, and evaluate its zero-shot performance across 54 KGs. We also finetune the pre-trained \ours on 57 KGs, including the three pre-training KGs, and evaluate its performance. These evaluation datasets are categorized into three distinct groups based on their original inference scenarios: (1) \textbf{Inductive $\mathcal{V}, \mathcal{R}$}, which tests fully inductive reasoning where both entities and relations are new at inference time; (2) \textbf{Inductive $\mathcal{V}$}, where relations are known but entities are new; and (3) \textbf{Transductive}, where the entity and relation sets remain identical between training and inference.  We evaluate performance on both entity and relation prediction tasks, comparing \ours against four KGFMs: \ultra~\citep{ultra}, \trix~\citep{trix}, \motif~\citep{motif}, and \flock~\citep{flock}. \motif returns out-of-memory (OOM) errors when processing certain KGs in the Transductive category. Additionally, it does not report its performance on relation prediction. Notably, while the baselines are trained separately for entity and relation prediction, \ours performs both tasks simultaneously using a single pre-trained model. Dataset details are in Appendix~\ref{app:data}.

\subsection{Knowledge Graph Completion}

Table~\ref{tb:kgc} shows the entity and relation prediction performance of \ours against existing KGFMs. For entity prediction, \ours achieves highly competitive results across all settings without relying on expensive query-specific message passing. In the zero-shot setting, it yields the highest average MRR, outperforming the strongest baseline, \flock~\citep{flock}, particularly by large margins in the Inductive $\mathcal{V}, \mathcal{R}$ category. In the finetuned setting, \ours achieves performance comparable to the baselines. For relation prediction, \ours consistently outperforms all baselines across every evaluation category, in both zero-shot and finetuned settings. These results demonstrate that \ours can construct transferable query-independent representations that support both entity and relation prediction on unseen KGs. More detailed results are in Appendix~\ref{app:detexp}.

\begin{table*}[t]
    \centering
    \small
    \caption{Entity and relation prediction in zero-shot (54 KGs) and finetuned (57 KGs) settings. Average is the average MRR over 54 KGs. Pre-trained is the MRR averaged over the 3 pre-training KGs.}
    \label{tb:kgc}
    \setlength{\tabcolsep}{0.5em}
    \begin{tabular}{c l cc cc cc cc cc}
        \toprule
        \multicolumn{2}{c}{\multirow{2}{*}[-0.5ex]{\textit{Entity Prediction}}} & \multicolumn{2}{c}{Inductive \sV, \sR} & \multicolumn{2}{c}{Inductive \sV} & \multicolumn{2}{c}{Transductive} & \multicolumn{2}{c}{Average} & \multicolumn{2}{c}{Pre-trained}\\
        \cmidrule(lr){3-4} \cmidrule(lr){5-6} \cmidrule(lr){7-8} \cmidrule(lr){9-10} \cmidrule(lr){11-12}
        & & \mrr & \hten & \mrr & \hten & \mrr & \hten & \mrr & \hten & \mrr & \hten\\
        \midrule
        \multirow{5}{*}{Zero-shot} & \ultra & 0.345 & 0.513 & 0.431 & 0.566 & 0.312 & 0.458 & 0.366 & 0.518 & -- & --\\
        & \trix & 0.368 & 0.540 & \underline{0.455} & 0.592 & \underline{0.339} & \underline{0.500} & 0.390 & 0.548 & -- & -- \\
        & \motif & 0.349 & 0.525 & 0.436 & 0.577 & OOM & OOM & OOM & OOM & -- & -- \\
        & \flock & \underline{0.369} & \underline{0.554} & \textbf{0.456} & \textbf{0.604} & \textbf{0.340} & \textbf{0.509} & \underline{0.391} & \underline{0.560} & -- & -- \\
        & \ours & \textbf{0.400} & \textbf{0.569} & 0.452 & \underline{0.598} & 0.331 & 0.494 & \textbf{0.401} & \textbf{0.561} & -- & --\\
        \midrule
        \multirow{5}{*}{Finetuned} & \ultra & 0.397 & 0.556 & 0.442 & 0.582 & 0.379 & 0.543 & 0.408 & 0.562 & \underline{0.407} & \textbf{0.568}\\
        & \trix & 0.401 & 0.556 & 0.459 & 0.594 & \textbf{0.390} & \textbf{0.558} & 0.418 & 0.569 & \textbf{0.415} & 0.563\\
        & \motif & 0.401 & 0.558 & 0.455 & 0.594 & OOM & OOM & OOM & OOM & \textbf{0.415} & \underline{0.565} \\
        & \flock & \underline{0.417} & \underline{0.576} & \textbf{0.473} & \textbf{0.619} & \underline{0.383} & \underline{0.544} & \textbf{0.427} & \textbf{0.582} & \textbf{0.415} & 0.561\\
        & \ours & \textbf{0.422} & \textbf{0.587} & \underline{0.462} & \underline{0.604} & 0.360 & 0.522 & \underline{0.421} & \underline{0.577} & 0.395 & 0.543 \\
        \midrule[\heavyrulewidth]
        \multicolumn{2}{c}{\multirow{2}{*}[-0.5ex]{\textit{Relation Prediction}}}& \multicolumn{2}{c}{Inductive \sV, \sR} & \multicolumn{2}{c}{Inductive \sV} & \multicolumn{2}{c}{Transductive} & \multicolumn{2}{c}{Average} & \multicolumn{2}{c}{Pre-trained}\\
        \cmidrule(lr){3-4} \cmidrule(lr){5-6} \cmidrule(lr){7-8} \cmidrule(lr){9-10} \cmidrule(lr){11-12}
         & & \mrr & \hone & \mrr & \hone & \mrr & \hone & \mrr & \hone & \mrr & \hone\\
        \midrule
                \multirow{4}{*}{Zero-shot} & \ultra & 0.785 & 0.691 & 0.714 & 0.590 & 0.629 & 0.507 & 0.724 & 0.613 & -- & --\\
        & \trix & 0.842 & 0.770 & 0.756 & 0.611 & 0.752 & 0.647 & 0.792 & 0.687 & -- & -- \\
        & \flock & \underline{0.898} & \underline{0.846} & \underline{0.864} & \underline{0.782} & \underline{0.873} & \underline{0.813} & \underline{0.881} & \underline{0.817} & -- & -- \\
        & \ours & \textbf{0.938} & \textbf{0.904} & \textbf{0.916} & \textbf{0.860} & \textbf{0.886} & \textbf{0.835} & \textbf{0.919} & \textbf{0.873} & -- & -- \\
        \midrule
        \multirow{4}{*}{Finetuned} & \ultra & 0.823 & 0.741 & 0.716 & 0.591 & 0.707 & 0.608 & 0.759 & 0.659 & 0.876 & \underline{0.817}\\
        & \trix & 0.850 & 0.785 & 0.759 & 0.615 & 0.785 & 0.693 & 0.804 & 0.706 & \underline{0.879} & 0.797\\
        & \flock & \underline{0.929} & \underline{0.889} & \underline{0.887} & \underline{0.808} & \underline{0.897} & \underline{0.844} & \underline{0.907} & \underline{0.851} & \textbf{0.977} & \textbf{0.959}\\
        & \ours & \textbf{0.949} & \textbf{0.920} & \textbf{0.921} & \textbf{0.867} & \textbf{0.913} & \textbf{0.869} & \textbf{0.931} & \textbf{0.890} & \textbf{0.977} & \textbf{0.959} \\
        \bottomrule
    \end{tabular}
\end{table*}

\subsection{Scalability Analysis}
\label{subsec:scale}

\begin{table}[t]
\small
\centering
\begin{minipage}[t]{0.51\textwidth}
    \centering
    \caption{Comparison of inference cost for zero-shot entity prediction on 54 KGs using an A6000 GPU.}
    \label{tab:scale}
    \setlength{\tabcolsep}{0.5em}
    \begin{tabular}{lcccc}
        \toprule
         & Time & \mrr & GPU Memory \\
        \midrule
        \ultra & 76 minutes & 0.366 & 33GB \\
        \trix & 144 minutes & 0.390 & 35GB \\
        \flock & 155 hours & 0.391 & 48GB \\
        \ours & \textbf{< 7 minutes} & \textbf{0.401} & \textbf{15GB} \\
        \bottomrule
    \end{tabular}
\end{minipage}%
\hfill
\begin{minipage}[t]{0.45\textwidth}
    \centering
    \caption{Zero-shot evaluation on Wikidata-5M using a single NVIDIA H200 GPU.}
    \label{tb:wd5m}
    \setlength{\tabcolsep}{0.5em}
    \begin{tabular}{cccc}
        \toprule
         & MRR & Runtime & Memory \\
        \midrule
        \trix  &  - & $>24$ hours & 112 GB \\
        \flock &  - & $>24$ hours & 124 GB \\
        \ultra & 0.174 & 120 minutes & 101 GB \\
        \ours  & \textbf{0.291}
               & \textbf{9 minutes}
               & \textbf{92 GB} \\
        \bottomrule
    \end{tabular}
\end{minipage}
\end{table}

We evaluate the scalability of \ours against baselines across 54 KGs for the zero-shot entity prediction task on a single NVIDIA RTX A6000 GPU, scaling baseline batch sizes to maximize their inference speed. In Table~\ref{tab:scale}, \ours demonstrates a significant advantage in both time and memory efficiency, requiring 6 minutes and 42 seconds with 15GB of peak GPU memory to perform entity prediction on all 54 KGs using 32 Monte Carlo Samples. In contrast, the baseline with the highest MRR, \flock, requires 155 hours with 48GB of GPU memory, while even the fastest baseline, \ultra, takes 76 minutes with 33GB. This computational advantage arises because \ours only requires computation on a KG once, whereas \flock uses a GRU to sequentially process multiple random walks per query, and \ultra and \trix require message passing over the entire KG for each query. Note that \ours did not utilize the \texttt{rspmm}~\citep{nbf} kernel, which is used by \ultra and \trix to accelerate message passing for relational graphs, leaving further room for improvement in \ours's scalability. We also provide per-KG encoding time for 54 KGs using 32 Monte Carlo Samples in Table~\ref{tb:encoding_time} of Appendix~\ref{app:detexp}.

\paragraph{Large-Scale Evaluation}
To examine the scalability of \ours on a large-scale KG, we evaluate \ours on Wikidata-5M, which contains approximately 5 million entities and 20 million triplets. We conduct zero-shot evaluation using a single NVIDIA H200 GPU. As shown in Table~\ref{tb:wd5m}, \ours completes inference in 9 minutes, whereas \ultra requires 120 minutes and \trix and \flock do not complete within 24 hours. \ours also outperforms \ultra while requiring less GPU memory. This demonstrates that \ours remains effective and computationally efficient on a million-scale KG.


\begin{table}[t]
    \centering
    \begin{minipage}[t]{0.42\textwidth}
        \centering
        \caption{Scaling of \ours with model dimension (zero-shot MRRs over 54 KGs).}
        \label{tb:dim_scaling}
        \begin{tabular}{lccc}
            \toprule
            & 32 & 64 & 128 \\
            \midrule
            Ent. & 0.364 & 0.383 & \textbf{0.401} \\
            Rel. & 0.908 & 0.915 & \textbf{0.919} \\
            \bottomrule
        \end{tabular}
    \end{minipage}
    \hfill
    \begin{minipage}[t]{0.54\textwidth}
        \centering
        \caption{Scaling of \ours with the number of pre-training KGs (zero-shot MRRs over 41 inductive KGs).}
        \label{tb:kg_scaling}
        \begin{tabular}{lcccc}
            \toprule
            & 1 & 2 & 3 & 4 \\
            \midrule
            Ent. & 0.396 & 0.407 & 0.423 & \textbf{0.430} \\
            Rel. & 0.921 & 0.919 & 0.927 & \textbf{0.935} \\
            \bottomrule
        \end{tabular}
    \end{minipage}
\end{table}

\paragraph{Scaling Behavior} We investigate how \ours scales with model size and the number of pre-training KGs. To evaluate scaling with model size, we pre-train \ours with embedding dimensions of 32, 64, and 128 and report the average
zero-shot performance across 54 KGs. As shown in Table~\ref{tb:dim_scaling}, increasing the embedding dimension improves
both entity and relation prediction. We also vary the number of pre-training KGs from one to four and evaluate the average zero-shot performance on 41 inductive KGs. We restrict this evaluation to inductive KGs to avoid fairness issues caused by using transductive KGs for pre-training. Table~\ref{tb:kg_scaling} shows that performance tends
to improve as the number of pre-training KGs increases. These results indicate that \ours tends to benefit from both increased model capacity and additional pre-training data within the evaluated ranges.

\subsection{Sensitivity Analysis and Task Transfer}
\label{subsec:addexp}

\begin{table}[t]
    \centering
    \caption{Effect of Monte Carlo sample size on zero-shot MRR of \ours over 54 KGs.}
    \label{tb:mc}
    \begin{tabular}{lcccccccc}
        \toprule
         & 1 & 2 & 4 & 8 & 16 & 32 & 64 & 128 \\
        \midrule
        Ent. & 0.371 & 0.382 & 0.393 & 0.397 & 0.400 & 0.401 & 0.401 & 0.402 \\
        Rel. & 0.899 & 0.904 & 0.911 & 0.917 & 0.918 & 0.919 & 0.919 & 0.919 \\
        \bottomrule
    \end{tabular}
\end{table}

\paragraph{Effect of Monte Carlo Sample Size}
Since \ours starts from randomly initialized entity and relation representations, we examine its sensitivity to the number of Monte Carlo samples used during inference. As shown in Table~\ref{tb:mc}, increasing the number of samples steadily improves zero-shot performance before plateauing at a stable convergence point. This indicates that averaging over multiple random initializations mitigates their effect on prediction performance. Appendix~\ref{app:add} shows additional analysis of multi-seed variance of \ours and runtime across varying numbers of queries.

\begin{wraptable}{r}{0.45\textwidth}
\centering
\vspace{-12pt}
\caption{Effect of the number of layers $K$ on the zero-shot MRR of \ours over 54 KGs.}
\label{tab:layers}
\begin{tabular}{lcccc}
\toprule
 & 8 & 10 & 12 & 14 \\
\midrule
Ent. & 0.389 & 0.393 & 0.401 & 0.390 \\
Rel. & 0.914 & 0.916 & 0.919 & 0.920 \\
\bottomrule
\end{tabular}
\vspace{-12pt}
\end{wraptable}

\paragraph{Effect of the Number of Layers}
We examine the sensitivity of \ours to the number of recursive layers $K$ by training \ours with $K \in \{8, 10, 12, 14\}$ layers. As shown in Table~\ref{tab:layers}, for all tested values of $K$, \ours remains competitive with the strongest baseline, \flock, in entity prediction and outperforms all baselines in relation prediction.

\begin{wraptable}{r}{0.52\textwidth}
    \centering
    \vspace{-12pt}
    \caption{Entity alignment results on OpenEA. Baseline results are adopted from \citet{eafm}.}
    \label{tb:transfer}
    \begin{tabular}{lrrr}
        \toprule
         & MRR & Hit@1 & Hit@10 \\
        \midrule
        \textsc{Ultra-LP} & 0.013 & 0.001 & 0.037 \\
        \textsc{Ultra-EA} & 0.477 & 0.385 & 0.635 \\
        \textsc{EAFM}    & \textbf{0.602}
                         & \textbf{0.517}
                         & \textbf{0.764} \\
        \ours            & \underline{0.558} & \underline{0.477} & \underline{0.706} \\
        \bottomrule
    \end{tabular}
\end{wraptable}

\paragraph{Task Transfer}
To examine whether the representations computed by \ours transfer beyond KG completion, we evaluate entity alignment on OpenEA~\citep{openea}. We use the same checkpoint pre-trained on three KGs for link prediction, without additional training or fine-tuning. We merge the source and target KGs by combining each training alignment pair into a single entity node, encode the unified KG with \ours, and rank candidate alignments for the remaining entities using the dot-product similarity of their embeddings. As shown in Table~\ref{tb:transfer}, \ours outperforms \textsc{Ultra-LP} and \textsc{Ultra-EA}. \textsc{Ultra-LP} is pre-trained for link prediction, whereas \textsc{Ultra-EA} is pre-trained for entity alignment. While \ours is outperformed by \textsc{EAFM}, a model designed and pre-trained specifically for entity alignment, these results demonstrate that its link-prediction-pretrained representations transfer to entity alignment without task-specific parameter learning.

\subsection{Qualitative Analysis}

\begin{figure}[t]
\includegraphics[width=\linewidth]{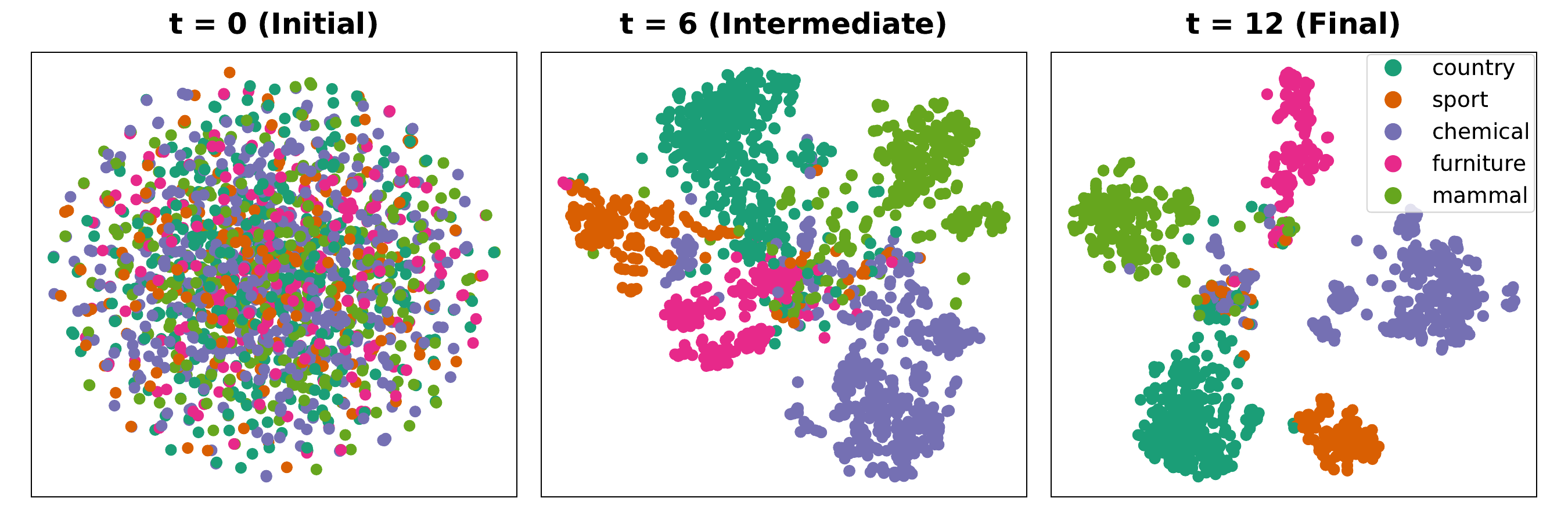}
\caption{t-SNE visualization of the entity representations ($\vx_t$) updated by \ours at different layers ($t=0, 6, 12$) on the NELL995 dataset under a zero-shot setting. As the layers proceed, the initially mixed random embeddings are refined and separated into five clusters.}
\label{fig:cluster}
\end{figure}

Figure~\ref{fig:cluster} shows t-SNE~\citep{tsne} plots of the entity representations in the NELL995 dataset computed by \ours under zero-shot inference, where each point represents an entity embedding and the colors represent entity categories. Among the categories provided in NELL~\citep{nell}, we select five to visualize: \textit{country, sport, chemical, furniture}, and \textit{mammal}. Starting from a random Gaussian initialization at $t=0$, \ours iteratively updates the embeddings $\vx_t$. As the layers progress, representations of entities belonging to the same category gradually group together, separating from those in other categories. At the final layer ($t=12$), the entities form five clusters, each corresponding to its respective category. This validates that \ours successfully generalizes to unseen KGs, effectively computing meaningful representations. In Appendix~\ref{app:add}, we further show that, on the 13 transductive KGs including NELL995, \ours with 12 layers substantially outperforms a KGE model trained with the same scoring function for 12 epochs, indicating that each layer of \ours goes beyond one iteration of KGE training.

\subsection{Ablation Study}
\begin{wraptable}{r}{0.45\textwidth}
    \centering
    \small
    \vspace{-12pt}
    \caption{Ablation Study of \ours. Zero-shot MRRs for entity prediction (Ent.) and relation prediction (Rel.) on 54 KGs are reported.}
    \label{tab:abl}
    \begin{tabular}{lcc}
        \toprule
         & Ent. & Rel. \\
         \midrule
         (i) w/o $\text{MLP}_\text{scale}$ & 0.377 & 0.910 \\
         (ii) w/o $\text{MLP}_\text{gate}$ & 0.369 & 0.904 \\
         (iii) $\vx_t=\vu_{x,t}$ & 0.342 & 0.908 \\
         (iv) w/o moments & 0.349 &  0.896 \\
         (v) w/o rand. init. & 0.296 & 0.856 \\ 
         \midrule
         (vi) w/o Rel. Pred. & 0.396 & 0.799 \\
         (vii) w/o Ent. Pred. & 0.260 & 0.914 \\
         \midrule
         \ours & \textbf{0.401} & \textbf{0.919}\\
        \bottomrule
    \end{tabular}
\end{wraptable}
We perform ablation studies to validate the components of \ours and the joint training objective. (i) removes  $\text{MLP}_\text{scale}$ to examine the effect of the dimension-wise scaling of the normalized message $\widetilde{\vm}_{x,t}$. (ii) removes the gating function $\text{MLP}_\text{gate}$ that adaptively controls the nonlinear residual transformation, while (iii) bypasses the entire gated residual refinement and directly uses $\vu_{x,t}$ as the representation of $x$ at the $t$-th layer. Removing the adaptive scaling or residual refinement degrades performance on both tasks, with the largest entity-prediction drop occurring when the residual refinement is entirely removed. (iv) removes the Adam-style moment statistics by replacing the normalized accumulated message $\widetilde{\vm}_{x,t}$ with the aggregated message $\va_{x,t}$ in Eq.~\ref{eq:upd}. This degrades
performance on both tasks, supporting the use of moment statistics. (v) replaces random initialization with a shared learnable vector for all entities and another for all relations, violating the distinguishability assumption of Theorem~\ref{thm:univ_emb}. The resulting substantial performance drop shows that random initialization is also important in practice. (vi) trains \ours only for entity prediction, while (vii) trains \ours only for relation prediction. Single-task training retains most of the performance on its supervised task but substantially degrades performance on the other task. Interestingly, performance on the task without direct supervision remains non-trivial, suggesting that coupling message-passing-based encoding with KGE-based decoding already guides the representations to align with the shared decoder. These results show that the representation-update components are beneficial and that joint training enables a single \ours model to effectively support both entity and relation prediction.

\section{Conclusion and Future Work}
\label{sec:conclusion}

We present \ours, the first query-agnostic KGFM that couples KGE-based decoding with message-passing-based encoding through a shared KGE scoring function. We demonstrate that \ours achieves competitive performance in the zero-shot setting for both entity and relation prediction tasks, while accelerating inference by 11$\times$ over the fastest baseline and by 1389$\times$ over the baseline with the highest MRR. Furthermore, we theoretically prove that \ours is a universal encoder for KGs. When paired with a fully expressive decoder, \ours is a universal approximator for task-specific functions, highlighting its potential utility in tasks beyond KG completion. By bridging classical KGE models and KGFMs, our work offers a unified perspective that paves the way for future research on KGs.

Building upon these contributions, several avenues for future work remain. While we have shown the universal approximation property of \ours, the theoretical conditions for its convergence to the optimal parameters remain to be characterized. Also, the relatively modest accuracy gains observed for entity prediction under the finetuning setting suggest that dedicated finetuning strategies could unlock even greater potential. We also plan to systematically investigate the interplay between our framework and various KGE scoring functions. Finally, extending \ours to encompass broader downstream KG tasks, such as complex logical query answering or knowledge graph question answering via integration with LLMs~\citep{kgfr}, will further generalize our approach.

\subsection*{AI use statement}

In this work, we have not used generative AI tools for assisting with translation, helping develop theoretical models or conceptual frameworks, formulating mathematical claims, providing critical ingredients for proving mathematical claims, assisting in the writing of proofs, proposing or refining hypotheses, designing or providing feedback on research methodology or experiments, implementing methods, supporting qualitative and thematic data analysis, interpreting results, and generating synthetic data sets and cleaning and reformatting datasets are not applicable to this work. Additionally, we used generative AI tools for editing a research paper to improve readability. We have reviewed all AI-assisted work. We have verified all AI-written materials. We take responsibility for the final content of this work, including text, claims or artifacts produced with the aid of generative AI.

\subsection*{Ethics statement}

This work introduces \ours, a highly efficient and expressive framework for KGFMs. By achieving competitive zero-shot performance with significantly reduced inference time, our method substantially lowers the computational barriers and energy consumption required for deploying large-scale relational reasoning systems. The improved efficiency of KGFMs can accelerate progress in critical domains that may heavily rely on complex relational data, such as biomedical research, drug discovery, and intelligent recommendation systems, particularly in resource-constrained environments.

However, the enhanced predictive power and zero-shot generalization capabilities of \ours also necessitate careful consideration of potential negative societal impacts. As with any model trained on large-scale, real-world datasets, our framework may inadvertently propagate existing historical and demographic biases that might be present in the underlying knowledge graphs. Therefore, we emphasize the importance of utilizing \ours as an assistive reasoning tool rather than a fully autonomous decision-maker. We encourage future research and real-world deployments to be accompanied by rigorous bias evaluation, fairness mitigation strategies, and human-in-the-loop validation to ensure safe, transparent, and equitable applications.

\subsection*{Reproducibility statement}

We describe the architecture and implementation of \ours in Section~\ref{sec:ours}. Complete proofs of our theoretical results are provided in Appendix~\ref{app:prf}. The experimental setup, dataset statistics, training and finetuning procedures, and hyperparameters are detailed in Section~\ref{sec:exp} and Appendix~\ref{app:exp}. Our implementation is publicly available at \url{https://github.com/bdi-lab/Muze}.



\bibliography{iclr2027_conference}
\bibliographystyle{iclr2027_conference}

\clearpage

\appendix
\section{Proofs of Section~\ref{subsec:univ}}\label{app:prf}
We provide the detailed proofs for the theoretical results presented in Section~\ref{subsec:univ}.

\subsection{Proof of Theorem~\ref{thm:univ_emb}}

\begin{proof}
Let $\sS = \bigcup_{G=(\sV,\sR,\sT) \in \sG}\bigcup_{x\in\sV\cup\sR} \{ \vx_0 \}$ be the set of all initial random embeddings for all entities and relations across all KGs in the finite set $\sG$. Since $\sG$ is finite and each $G \in \sG$ contains a finite number of entities and relations, the set $\sS$ is finite. By the assumption of distinguishable random initializations, all elements in $\sS$ are distinct. That is, for any two different elements $x$ and $y$, $\vx_0 \neq \vy_0$.

Let $\vx^*$ denote the target embedding of $x$ in $\mE^*_G$. Because all points in the finite set $\sS$ are uniquely distinguishable, there exists a well-defined deterministic mapping $h: \sS \to \mathbb{R}^d$ such that $h(\vx_0) = \vx^*$ for all $x$. Since $\sS$ is a finite discrete subset of $\mathbb{R}^d$, we can extend $h$ to a continuous function $F: \Omega \to \mathbb{R}^d$, where $\Omega \subset \mathbb{R}^d$ is a compact domain that entirely contains $\sS$.

By the Universal Approximation Theorem~\citep{uat}, an MLP with at least one hidden layer and a non-linear activation function can approximate any continuous function on a compact set to arbitrary precision. Let $N = \max_{G=(\sV,\sR,\sT) \in \sG} (|\sV| + |\sR|)$ be the maximum number of total entities and relations in any KG within $\sG$. We set a strictly positive approximation error bound $\epsilon' = \frac{\epsilon_\text{err}}{\sqrt{N}}$. According to the Universal Approximation Theorem, there exists a parameter configuration of $\text{MLP}_\text{upd}$ such that for all $\vx \in \Omega$, $\|\text{MLP}_\text{upd}(\vx) - (F(\vx)-\vx)\|_2 < \epsilon' $.

Now, we configure the remaining hyperparameters, the scoring function $f$ used for message passing, and the learnable parameters of \ours to eliminate updates other than those from $\text{MLP}_\text{upd}$. We set $\va_{x,t}=0$ by utilizing a constant scoring function $f(\vs,\vp,\vo)=0$ used for aggregation, and set $\widetilde{\lambda}=0$. This yields $\vu_{x,1}=\vx_0$. Also, by setting all parameters in $\text{MLP}_\text{gate}$ to 0 and configuring $\eta_1=1$ and $\widetilde{\gamma}=2$, the coefficient of the residual update becomes $2\sigma(0)=1$. Under this configuration, the update at the first layer simplifies to $\vx_1=\vx_0+\text{MLP}_\text{upd}(\vx_0)$. By setting $K=1$, we ensure that $\vx_1$ is the final output of \ours. 

For every element $x$, the squared Euclidean distance to the target embedding is bounded by:
\begin{equation}
\|\vx_{1} - \vx^*\|_2^2 = \|\vx_{0} + \text{MLP}_\text{upd}(\vx_{0}) - F(\vx_{0})\|_2^2 = \|\text{MLP}_\text{upd}(\vx_{0})  - (F(\vx_{0}) - \vx_{0})\|_2^2 < (\epsilon')^2 = \frac{\epsilon_\text{err}^2}{N} 
\end{equation} 
Finally, we compute the Frobenius norm of the error matrix for the entire KG $G$. Summing the squared errors over all entities and relations in $G=(\sV,\sR,\sT)$, we obtain:
\begin{equation}
    \|\mE_G - \mE^*_G\|_F = \sqrt{ \sum_{x\in\sV\cup\sR}\|\vx_1 - \vx^*\|_2^2 } < \sqrt{ N \cdot \frac{\epsilon_\text{err}^2}{N} } = \epsilon_\text{err}
\end{equation} This inequality holds uniformly for every $G \in \sG$ under the same parameter configuration of \ours.
\end{proof}

\subsection{Proof of Corollary~\ref{cor:univ_task}}

\begin{proof}
Let $f^*_G$ be the ground-truth function for a given task on a specific KG $G \in \sG$. By the assumption that the decoder, denoted as $\mathcal{D}$, is fully expressive, there exists a set of optimal target embeddings $\mE^*_G$ such that $\mathcal{D}$ perfectly reconstructs the target function: $\mathcal{D}(\mE^*_G) = f^*_G$.
Since we assume a continuous decoder, for any arbitrarily small error tolerance $\epsilon_\text{err} > 0$, there exists an intermediate embedding error bound $\epsilon_\text{emb} > 0$ such that for any generated embedding matrix $\mE_G$, if $\|\mE_G - \mE^*_G\|_F < \epsilon_\text{emb}$, the output functional error is strictly bounded by $\|\mathcal{D}(\mE_G) - \mathcal{D}(\mE^*_G)\| < \epsilon_\text{err}$.

According to Theorem~\ref{thm:univ_emb}, given distinguishable random initializations, there exists a single parameter configuration of \ours that produces output embeddings $\mE_G$ satisfying $\|\mE_G - \mE^*_G\|_F < \epsilon_\text{emb}$ uniformly for all $G \in \sG$. By composing the output embeddings of \ours with the continuous and fully expressive decoder $\mathcal{D}$, we obtain:
\begin{equation}
 \|\mathcal{D}(\mE_G) - f^*_G\| = \|\mathcal{D}(\mE_G) - \mathcal{D}(\mE^*_G)\| < \epsilon_\text{err}
 \end{equation}

This inequality holds for every $G \in \sG$ with the same parameter configuration of \ours. Consequently, when paired with a continuous and fully expressive decoder, \ours can approximate any task-specific function to an arbitrary degree of accuracy $\epsilon_\text{err}$.
\end{proof}

\section{Experimental Details}\label{app:exp}
We provide dataset statistics used in our experiments and additional implementation details for \ours.

\subsection{Dataset Statistics}\label{app:data}

Tables~\ref{tb:ind_vr},~\ref{tb:ind_v}, and~\ref{tb:trans} report the statistics of the KG datasets designed for the `Inductive $|\sV|$, $|\sR|$', `Inductive $|\sV|$', and `Transductive' settings, respectively. For the inductive datasets, we report the statistics of the training KG $G_\text{tr}=(\sV_\text{tr}, \sR_\text{tr}, \sT_\text{tr})$ used for training, the validation KG $G_\text{val}=(\sV_\text{val}, \sR_\text{val}, \sT_\text{val})$ used for validation, and the test KG $G_\text{test}=(\sV_\text{test}, \sR_\text{test}, \sT_\text{test})$ used for test, respectively. $\sF_\text{val}$ and $\sF_\text{test}$ denote the sets of triplets used to evaluate validation and test performance, respectively. By default, entity prediction includes both head and tail entities, except for the three datasets in the Transductive category (as indicated in Table~\ref{tb:trans}), where only tail entity prediction is evaluated following existing literature.


\subsection{Additional Implementation Details of \ours}\label{app:impl}

We use PyTorch 2.6~\citep{pytorch} and CUDA 11.8. Following the standard practice~\citep{compgcn} for KGs, we added inverse triplets to all datasets. \ours was pre-trained on a single NVIDIA GeForce RTX 3090 GPU. For finetuning, we utilized an NVIDIA RTX A6000 for the Transductive datasets, and an RTX 3090 for both the Inductive $\sV$ and Inductive $\sV, \sR$ settings. Throughout both the pre-training and finetuning phases, the model was optimized jointly for entity and relation prediction. Consequently, a single, unified model was used to evaluate both tasks on all datasets.

For model optimization, we employed the AdamW optimizer. Within each layer, we clip the aggregated gradient-based message $\va_{x,t}$ independently for each entity and relation at a threshold $c$, based on their respective root mean square (RMS) values, i.e., $\sqrt{\|\va_{x,t}\|_2^2/d}$. Furthermore, weight decay $\lambda$ was exclusively applied to the MLP parameters.

We adopted distinct sampling strategies for pre-training and finetuning. During pre-training, at each step, we first randomly sampled one of the three pre-training KGs. We then dynamically split the sampled KG into two disjoint sets: one for message passing and one for computing the loss. To prevent the message passing subset from becoming overly small, the split ratio was drawn from a uniform distribution $\sU(0,1)$ and then square-rooted. From the loss-computation split, we randomly sampled a mini-batch of $B$ triplets, discarding the remainder for that step. During finetuning, however, we employed a fixed split ratio $\delta$ and dynamically resplit the KG at the beginning of each epoch. All triplets assigned to the loss-computation split were utilized for training, processed in mini-batches of size $B$. \ours was pre-trained for a maximum of 150,000 steps with an early stopping patience of 30,000 steps. The pre-training of \ours requires approximately 13.5 hours, consuming a peak memory of 20GB.\footnote{For comparison, it is reported that \flock~\citep{flock} typically takes about three days and 28GB of GPU memory for pre-training.} For finetuning, the model was trained for up to 10 epochs, applying an early stopping patience of 2 epochs. 

Table~\ref{tb:hp} details the hyperparameters of \ours used for pre-training and finetuning. In the table, `lr' denotes the constant learning rate used during finetuning, while N/A indicates hyperparameters that are not applicable to pre-training. Across all experiments, we set the dimension $d=128$, the number of layers $K=12$, the number of negative samples $n=1$, and the number of layers for $\text{MLP}_\text{upd}$ to 3, and the number of layers for the other MLPs to 2. We utilized GELU~\citep{gelu} activations and applied a gradient clipping threshold of $1.0$ for training \ours. For pre-training, we employed a cosine learning rate scheduler with a linear warmup over the first 15,000 steps~\citep{coslin}. The maximum and the minimum learning rates for the scheduler were set to 0.001 and 0.0005, respectively. The best validation performance was achieved at step 145,000. During finetuning, a constant learning rate was maintained across epochs.

\begin{table}[t]
    \small
    \centering
    \setlength{\tabcolsep}{0.4em}
    \caption{Statistics for KGs in the `Inductive $\sV$, $\sR$' category.}
    \label{tb:ind_vr}
    \begin{tabular}{rcccccccccccc}
    \toprule
 & $|\sV_\text{tr}|$ & $|\sR_\text{tr}|$ & $|\sT_\text{tr}|$ & $|\sV_\text{val}|$ & $|\sR_\text{val}|$ & $|\sT_\text{val}|$ & $|\sF_\text{val}|$ & $|\sV_\text{test}|$ & $|\sR_\text{test}|$ & $|\sT_\text{test}|$ & $|\sF_\text{test}|$ \\
 \midrule
 FB-25~\citeyearpar{ingram}  & 5190 & 163 & 91571 & 4097 & 216 & 17147 & 5716 & 4097 & 216 & 17147 & 5716  \\
 FB-50~\citeyearpar{ingram}  & 5190 & 153 & 85375 & 4445 & 205 & 11636 & 3879 & 4445 & 205 & 11636 & 3879  \\
 FB-75~\citeyearpar{ingram}  & 4659 & 134 & 62809 & 2792 & 186 & 9316 & 3106 & 2792 & 186 & 9316 & 3106  \\
 FB-100~\citeyearpar{ingram}  & 4659 & 134 & 62809 & 2624 & 77 & 6987 & 2329 & 2624 & 77 & 6987 & 2329  \\
 WK-25~\citeyearpar{ingram}  & 12659 & 47 & 41873 & 3228 & 74 & 3391 & 1130 & 3228 & 74 & 3391 & 1131  \\
 WK-50~\citeyearpar{ingram}  & 12022 & 72 & 82481 & 9328 & 93 & 9672 & 3224 & 9328 & 93 & 9672 & 3225  \\
 WK-75~\citeyearpar{ingram}  & 6853 & 52 & 28741 & 2722 & 65 & 3430 & 1143 & 2722 & 65 & 3430 & 1144  \\
 WK-100~\citeyearpar{ingram}  & 9784 & 67 & 49875 & 12136 & 37 & 13487 & 4496 & 12136 & 37 & 13487 & 4496  \\
 NL-0~\citeyearpar{ingram}  & 1814 & 134 & 7796 & 2026 & 112 & 2287 & 763 & 2026 & 112 & 2287 & 763  \\
 NL-25~\citeyearpar{ingram}  & 4396 & 106 & 17578 & 2146 & 120 & 2230 & 743 & 2146 & 120 & 2230 & 744  \\
 NL-50~\citeyearpar{ingram}  & 4396 & 106 & 17578 & 2335 & 119 & 2576 & 859 & 2335 & 119 & 2576 & 859  \\
 NL-75~\citeyearpar{ingram}  & 2607 & 96 & 11058 & 1578 & 116 & 1818 & 606 & 1578 & 116 & 1818 & 607  \\
 NL-100~\citeyearpar{ingram}  & 1258 & 55 & 7832 & 1709 & 53 & 2378 & 793 & 1709 & 53 & 2378 & 793  \\
 MT1-tax~\citeyearpar{mtdea}  & 10000 & 10 & 17178 & 10000 & 10 & 17178 & 1908 & 10000 & 9 & 16526 & 1834   \\
 MT1-health~\citeyearpar{mtdea}  & 10000 & 7 & 14371 & 10000 & 7 & 14371 & 1596 & 10000 & 7 & 14110 & 1566   \\
 MT2-org~\citeyearpar{mtdea}  & 10000 & 10 & 23233 & 10000 & 10 & 23233 & 2581 & 10000 & 11 & 21976 & 2441  \\
 MT2-sci~\citeyearpar{mtdea}  & 10000 & 16 & 16471 & 10000 & 16 & 16471 & 1830 & 10000 & 16 & 14852 & 1650  \\
 MT3-art~\citeyearpar{mtdea}  & 10000 & 45 & 27262 & 10000 & 45 & 27262 & 3026 & 10000 & 45 & 28023 & 3113  \\
 MT3-infra~\citeyearpar{mtdea}  & 10000 & 24 & 21990 & 10000 & 24 & 21990 & 2443 & 10000 & 27 & 21646 & 2405  \\
 MT4-sci~\citeyearpar{mtdea}  & 10000 & 42 & 12576 & 10000 & 42 & 12576 & 1397 & 10000 & 42 & 12516 & 1388  \\
 MT4-health~\citeyearpar{mtdea}  & 10000 & 21 & 15539 & 10000 & 21 & 15539 & 1725 & 10000 & 20 & 15337 & 1703  \\
Metafam~\citeyearpar{mtdea}  & 1316 & 28 & 13821 & 1316 & 28 & 13821 & 590 & 656 & 28 & 7257 & 184   \\
 FBNELL~\citeyearpar{mtdea}  & 4636 & 100 & 10275 & 4636 & 100 & 10275 & 1055 & 4752 & 183 & 10685 & 597   \\
\bottomrule
\end{tabular}
\end{table}

\begin{table}[t]
    \small
    \centering
     \caption{Statistics for KGs in the `Inductive $\sV$' category.}
    \label{tb:ind_v}
    \begin{tabular}{rccccccccccc}
\toprule
  & $|\sR|$ & $|\sV_\text{tr}|$ & $|\sT_\text{tr}|$ & $|\sV_\text{val}|$ & $|\sT_\text{val}|$ & $|\sF_\text{val}|$ & $|\sV_\text{test}|$ & $|\sT_\text{test}|$ & $|\sF_\text{test}|$ \\
\midrule
 FB-v1~\citeyearpar{grail}  & 180 & 1594 & 4245 & 1594 & 4245 & 489 & 1093 & 1993 & 411 \\
 FB-v2~\citeyearpar{grail} & 200 & 2608 & 9739 & 2608 & 9739 & 1166 & 1660 & 4145 & 947  \\
 FB-v3~\citeyearpar{grail}  & 215 & 3668 & 17986 & 3668 & 17986 & 2194 & 2501 & 7406 & 1731  \\
 FB-v4~\citeyearpar{grail}  & 219 & 4707 & 27203 & 4707 & 27203 & 3352 & 3051 & 11714 & 2840 \\
 WN-v1~\citeyearpar{grail}  & 9 & 2746 & 5410 & 2746 & 5410 & 630 & 922 & 1618 & 373  \\
 WN-v2~\citeyearpar{grail}  & 10 & 6954 & 15262 & 6954 & 15262 & 1838 & 2757 & 4011 & 852  \\
 WN-v3~\citeyearpar{grail}  & 11 & 12078 & 25901 & 12078 & 25901 & 3097 & 5084 & 6327 & 1143  \\
 WN-v4~\citeyearpar{grail}  & 9 & 3861 & 7940 & 3861 & 7940 & 934 & 7084 & 12334 & 2823  \\
 NL-v1~\citeyearpar{grail}  & 14 & 3103 & 4687 & 3103 & 4687 & 414 & 225 & 833 & 201  \\
 NL-v2~\citeyearpar{grail}  & 88 & 2564 & 8219 & 2564 & 8219 & 922 & 2086 & 4586 & 935  \\
 NL-v3~\citeyearpar{grail}  & 142 & 4647 & 16393 & 4647 & 16393 & 1851 & 3566 & 8048 & 1620  \\
 NL-v4~\citeyearpar{grail}  & 76 & 2092 & 7546 & 2092 & 7546 & 876 & 2795 & 7073 & 1447  \\
 HM 1k~\citeyearpar{hm} & 11 & 36237 & 93364 & 36311 & 93364 & 1771 & 9899 & 18638 & 476 \\
 HM 3k~\citeyearpar{hm}  & 11 & 32118 & 71097 & 32250 & 71097 & 1201 & 19218 & 38285 & 1349  \\
 HM 5k~\citeyearpar{hm} & 11 & 28601 & 57601 & 28744 & 57601 & 900 & 23792 & 48425 & 2124  \\
 Indigo-BM~\citeyearpar{indigo} & 229 & 12721 & 121601 & 12797 & 121601 & 14121 & 14775 & 250195 & 14904  \\
 ILPC Small~\citeyearpar{ilpc} & 48 & 10230 & 78616 & 6653 & 20960 & 2908 & 6653 & 20960 & 2902  \\
 ILPC Large~\citeyearpar{ilpc} & 65 & 46626 & 202446 & 29246 & 77044 & 10179 & 29246 & 77044 & 10184 \\
\bottomrule
\end{tabular}
\end{table}

\begin{table}[t]
    \small
    \centering
    \caption{Statistics for KGs in the `Transductive' category. Entity Position denotes the position of the prediction for entity prediction task.}
    \label{tb:trans}
\begin{tabular}{rccccccc}
\toprule
& $|\sV|$ & $|\sR|$ & $|\sT_\text{tr}|$ & $|\sF_\text{val}|$ & $|\sF_\text{test}|$ & Entity Position \\
\midrule
FB15K237~\citeyearpar{fb}  & 14541 & 237 & 272115 & 17535 & 20466 & head/tail \\
WN18RR~\citeyearpar{conve}  & 40943 & 11 & 86835 & 3034 & 3134 & head/tail  \\
CoDEx-M~\citeyearpar{codex}  & 17050 & 51 & 185584 & 10310 & 10311 & head/tail  \\
NELL995~\citeyearpar{nellkg} & 74536 & 200 & 149678 & 543 & 2818 & head/tail \\
NELL23k~\citeyearpar{dackgr}  & 22925 & 200 & 25445 & 4961 & 4952 & head/tail \\
WDsinger~\citeyearpar{dackgr} & 10282 & 135 & 16142 & 2163 & 2203 & head/tail  \\
ConceptNet100k~\citeyearpar{cnkg}  & 78334  & 34   & 100000   & 1200       & 1200    & head/tail \\
 CoDEx-S~\citeyearpar{codex}  & 2034 & 42 & 32888 & 1827 & 1828 & head/tail \\
CoDEx-L~\citeyearpar{codex} & 77951 & 69 & 551193 & 30622 & 30622 & head/tail \\
YAGO3-10~\citeyearpar{yago} & 123182 & 37 & 1079040 & 5000 & 5000 & head/tail  \\
AristoV4~\citeyearpar{aristo}       & 44949  & 1605 & 242567  & 20000      & 20000  & head/tail \\
DBpedia100k~\citeyearpar{dbpedia}    & 99604  & 470  & 597572  & 50000      & 50000  & head/tail \\
Hetionet~\citeyearpar{hetio} & 45158 & 24 & 2025177 & 112510 & 112510 & head/tail  \\
FB15K237(10)~\citeyearpar{dackgr}  & 11512 & 237 & 27211 & 15624 & 18150 & tail  \\
FB15K237(20)~\citeyearpar{dackgr} & 13166 & 237 & 54423 & 16963 & 19776 & tail \\
FB15K237(50)~\citeyearpar{dackgr}  & 14149 & 237 & 136057 & 17449 & 20324 & tail \\
\bottomrule
\end{tabular}
\end{table}

\begin{table}[t]
\centering
\small
    \caption{Hyperparameters of \ours for pre-training and finetuning on 57 KG datasets.}
\begin{tabular}{lcccccccccc}
\toprule
\label{tb:hp}
\setlength{\tabcolsep}{0.5em}
& lr & dropout & $B$ & $c$ & $\delta$ & epoch & label smoothing & weight decay \\
\midrule
Pre-training & N/A & 0.05 & 1024 & 1.0 & N/A & N/A & 0.1 & 0.01 \\
\midrule
FB-25 & 0.001 & 0.05 & 1024 & 1.0 & 0.4 & 3 & 0.01 & 0.0 \\
FB-50 & 0.001 & 0.05 & 512 & 10.0 & 0.3 & 6 & 0.01 & 0.001 \\
FB-75 & 0.0003 & 0.01 & 1024 & 1.0 & 0.3 & 1 & 0.0 & 0.0001 \\
FB-100 & 0.0002 & 0.05 & 1024 & 1.0 & 0.2 & 1 & 0.0 & 0.0001 \\
WK-25 & 0.002 & 0.1 & 1024 & 1.0 & 0.1 & 4 & 0.0 & 0.0001 \\
WK-50 & 0.0005 & 0.1 & 2048 & 1.0 & 0.4 & 3 & 0.0 & 0.01 \\
WK-75 & 0.0002 & 0.01 & 1024 & 1.0 & 0.5 & 2 & 0.0 & 0.01 \\
WK-100 & 0.0005 & 0.1 & 2048 & 1.0 & 0.7 & 1 & 0.0 & 0.01 \\
NL-0 & 0.002 & 0.05 & 1024 & 1.0 & 0.5 & 3 & 0.0 & 0.001 \\
NL-25 & 0.001 & 0.05 & 1024 & 1.0 & 0.3 & 4 & 0.0 & 0.001 \\
NL-50 & 0.001 & 0.05 & 1024 & 1.0 & 0.3 & 6 & 0.0 & 0.01 \\
NL-75 & 0.001 & 0.05 & 1024 & 1.0 & 0.3 & 7 & 0.0 & 0.01 \\
NL-100 & 0.001 & 0.01 & 1024 & 1.0 & 0.4 & 2 & 0.0 & 0.01 \\
MT1-tax & 0.001 & 0.01 & 1024 & 1.0 & 0.3 & 5 & 0.1 & 0.01\\
MT1-health & 0.0005 & 0.01 & 1024 & 1.0 & 0.3 & 10 & 0.0 & 0.01\\
MT2-org & 0.0005 & 0.01 & 1024 & 1.0 & 0.45 & 5 & 0.0 & 0.1\\
MT2-sci & 0.001 & 0.01 & 1024 & 1.0 & 0.3 & 6 & 0.0 & 0.01\\
MT3-art & 0.002 & 0.01 & 1024 & 1.0 & 0.4 & 6 & 0.01 & 0.01\\
MT3-infra & 0.001 & 0.01 & 512 & 1.0 & 0.55 & 9 & 0.01 & 0.00001\\
MT4-sci & 0.0004 & 0.01 & 128 & 1.0 & 0.45 & 5 & 0.0 & 0.0 \\
MT4-health & 0.0005 & 0.01 & 256 & 1.0 & 0.5 & 10 & 0.1 & 0.00001\\
Metafam & 0.001 & 0.01 & 256 & 1.0 & 0.7 & 10 & 0.05 & 0.0001 \\
FBNELL & 0.0015 & 0.01 & 256 & 1.0 & 0.5 & 5 & 0.05 & 0.001 \\
\midrule
FB-v1 & 0.001 & 0.01 & 1024 & 1.0 & 0.5 & 7 & 0.1 & 0.01 \\
FB-v2 & 0.002 & 0.01 & 1024 & 1.0 & 0.6 & 6 & 0.0 & 0.001 \\
FB-v3 & 0.0005 & 0.01 & 512 & 1.0 & 0.5 & 5 & 0.0 & 0.01 \\
FB-v4 & 0.0004 & 0.01 & 128 & 1.0 & 0.55 & 10 & 0.0 & 0.001 \\
WN-v1 & 0.001 & 0.01 & 256 & 1.0 & 0.6 & 6 & 0.0 & 0.01 \\
WN-v2 & 0.0005 & 0.01 & 1024 & 1.0 & 0.4 & 4 & 0.0 & 0.001 \\
WN-v3 & 0.001 & 0.01 & 1024 & 1.0 & 0.5 & 3 & 0.0 & 0.001 \\
WN-v4 & 0.001 & 0.01 & 512 & 1.0 & 0.4 & 6 & 0.0 & 0.00001 \\
NL-v1 & 0.001 & 0.01 & 512 & 1.0 & 0.5 & 6 & 0.01 & 0.001 \\
NL-v2 & 0.0015 & 0.01 & 512 & 1.0 & 0.6 & 5 & 0.01 & 0.0001 \\
NL-v3 & 0.001 & 0.01 & 256 & 1.0 & 0.5 & 9 & 0.0 & 0.0001 \\
NL-v4 & 0.001 & 0.05 & 1024 & 1.0 & 0.5 & 10 & 0.0 & 0.001 \\
HM 1k & 0.0005 & 0.01 & 512 & 1.0 & 0.3 & 9 & 0.0 & 0.1 \\
HM 3k & 0.0004 & 0.01 & 256 & 1.0 & 0.35 & 10 & 0.0 & 0.0001 \\
HM 5k & 0.001 & 0.01 & 2048 & 1.0 & 0.3 & 2 & 0.0 & 0.01 \\
Indigo-BM & 0.0005 & 0.01 & 512 & 1.0 & 0.6 & 4 & 0.0 & 0.01 \\
ILPC Small & 0.001 & 0.01 & 1024 & 1.0 & 0.3 & 4 & 0.0 & 0.01 \\
ILPC Large & 0.0004 & 0.01 & 256 & 1.0 & 0.35 & 8 & 0.0 & 0.001 \\
\midrule
NELL995 & 0.0002 & 0.1 & 1024 & 1.0 & 0.5 & 5 & 0.0 & 0.1 \\
NELL23k & 0.002 & 0.01 & 1024 & 1.0 & 0.5 & 7 & 0.01 & 0.001 \\
WDsinger & 0.001 & 0.01 & 512 & 1.0 & 0.6 & 8 & 0.0 & 0.01 \\
ConceptNet100k & 0.0005 & 0.01 & 512 & 1.0 & 0.4 & 6 & 0.01 & 0.001 \\
CoDEx-S & 0.0005 & 0.01 & 512 & 1.0 & 0.7 & 6 & 0.0 & 0.001 \\
CoDEx-L & 0.0004 & 0.01 & 256 & 1.0 & 0.5 & 6 & 0.0 & 0.0001 \\
YAGO3-10 & 0.0005 & 0.01 & 512 & 1.0 & 0.7 & 4 & 0.0 & 0.01 \\
AristoV4 & 0.001 & 0.01 & 512 & 10.0 & 0.7 & 9 & 0.1 & 0.001 \\
DBpedia100k & 0.0001 & 0.01 & 512 & 10.0 & 0.7 & 10 & 0.0 & 0.0001 \\
Hetionet & 0.0002 & 0.01 & 1024 & 1.0 & 0.7 & 10 & 0.1 & 0.01 \\
FB15K237(10) & 0.001 & 0.01 & 256 & 1.0 & 0.5 & 9 & 0.0 & 0.0001 \\
FB15K237(20) & 0.001 & 0.01 & 512 & 1.0 & 0.5 & 8 & 0.0 & 0.001 \\
FB15K237(50) & 0.002 & 0.01 & 2048 & 1.0 & 0.5 & 9 & 0.0 & 0.001 \\
\midrule
FB15K237 & 0.0005 & 0.01 & 2048 & 1.0 & 0.55 & 10 & 0.0 & 0.01 \\
WN18RR & 0.0005 & 0.01 & 256 & 1.0 & 0.65 & 6 & 0.0 & 0.1 \\
CoDEx-M & 0.0004 & 0.01 & 256 & 1.0 & 0.55 & 7 & 0.01 & 0.001 \\
\bottomrule
\end{tabular}
\end{table}

For the scaling analysis in Sec.~\ref{subsec:addexp}, we progressively increase the number of pre-training KGs using nested subsets: FB15K237 for one KG; FB15K237 and WN18RR for two; FB15K237, WN18RR, and CoDEx-M for three; and FB15K237, WN18RR, CoDEx-M, and NELL995 for four.

\FloatBarrier

\section{Detailed Experimental Results}\label{app:detexp}

Tables~\ref{tb:ze} and~\ref{tb:fe} report per-dataset performance comparisons between \ours and existing KGFMs on the entity prediction task under zero-shot and finetuned settings, respectively. \ours demonstrates comparable or state-of-the-art performance on most datasets. Similarly, Tables~\ref{tb:zr} and~\ref{tb:fr} present the per-dataset results for the relation prediction task under zero-shot and finetuned settings, respectively, showing that \ours achieves state-of-the-art results across the majority of the datasets. Table~\ref{tb:encoding_time} reports the per-dataset encoding time of \ours on the 54 KGs used for zero-shot inference, with 32 Monte Carlo samples per KG.

\begin{table}[t]
\centering
\small
    \caption{Zero-shot entity prediction results on 54 KG datasets.}
\begin{tabular}{lcccccccccc}
\toprule
\label{tb:ze}
\setlength{\tabcolsep}{0.5em}
 & \multicolumn{2}{c}{\ultra} & \multicolumn{2}{c}{\motif} & \multicolumn{2}{c}{\trix} & \multicolumn{2}{c}{\flock} & \multicolumn{2}{c}{\ours} \\
\cmidrule(lr){2-3} \cmidrule(lr){4-5} \cmidrule(lr){6-7} \cmidrule(lr){8-9} \cmidrule(lr){10-11}
& \mrr & \hten & \mrr & \hten & \mrr & \hten & \mrr & \hten & \mrr & \hten \\
\midrule
FB-25 & 0.388 & 0.640 & 0.384 & 0.640 & \underline{0.393} & 0.650 & \textbf{0.404} & \textbf{0.664} & 0.392 & \underline{0.662} \\
FB-50 & 0.338 & 0.543 & 0.338 & 0.546 & 0.334 & 0.547 & \textbf{0.352} & \textbf{0.566} & \underline{0.344} & \underline{0.563} \\
FB-75 & 0.403 & 0.604 & 0.399 & 0.614 & 0.401 & 0.611 & \textbf{0.418} & \textbf{0.622} & \underline{0.406} & \underline{0.621} \\
FB-100 & 0.449 & 0.642 & 0.428 & 0.628 & 0.436 & 0.635 & \underline{0.452} & \textbf{0.663} & \textbf{0.453} & \underline{0.660} \\
WK-25 & \textbf{0.316} & \textbf{0.532} & \underline{0.311} & 0.493 & 0.305 & 0.496 & 0.280 & 0.491 & 0.292 & \underline{0.507} \\
WK-50 & \textbf{0.166} & \textbf{0.324} & 0.163 & 0.314 & \textbf{0.166} & 0.313 & 0.136 & 0.278 & \underline{0.165} & \underline{0.323} \\
WK-75 & 0.365 & 0.537 & 0.366 & \underline{0.540} & 0.368 & 0.513 & \underline{0.382} & 0.538 & \textbf{0.388} & \textbf{0.566} \\
WK-100 & 0.164 & 0.286 & 0.164 & 0.282 & \underline{0.188} & 0.299 & 0.187 & \underline{0.304} & \textbf{0.190} & \textbf{0.311} \\
NL-0 & 0.342 & 0.523 & 0.324 & 0.497 & \underline{0.385} & 0.549 & 0.381 & \underline{0.606} & \textbf{0.399} & \textbf{0.619} \\
NL-25 & \textbf{0.395} & 0.569 & 0.348 & 0.498 & 0.377 & 0.589 & 0.345 & \underline{0.590} & \underline{0.389} & \textbf{0.628} \\
NL-50 & \underline{0.407} & \underline{0.570} & 0.373 & 0.532 & 0.404 & 0.548 & 0.366 & 0.565 & \textbf{0.412} & \textbf{0.600} \\
NL-75 & \underline{0.368} & \underline{0.547} & 0.314 & 0.512 & 0.351 & 0.525 & 0.311 & 0.524 & \textbf{0.373} & \textbf{0.584} \\
NL-100 & 0.471 & 0.651 & 0.438 & 0.647 & \underline{0.486} & 0.676 & 0.452 & \underline{0.692} & \textbf{0.490} & \textbf{0.722} \\
MT1-tax & 0.224 & 0.305 & 0.325 & 0.448 & \underline{0.358} & \underline{0.452} & 0.282 & 0.383 & \textbf{0.364} & \textbf{0.457} \\
MT1-health & 0.298 & 0.374 & 0.326 & 0.398 & \underline{0.376} & 0.457 & \textbf{0.385} & \textbf{0.481} & 0.374 & \underline{0.458} \\
MT2-org & 0.095 & 0.159 & 0.092 & 0.154 & 0.091 & 0.156 & \textbf{0.100} & \underline{0.163} & \underline{0.098} & \textbf{0.170} \\
MT2-sci & 0.258 & 0.354 & 0.286 & 0.435 & \underline{0.323} & \underline{0.465} & 0.318 & 0.458 & \textbf{0.351} & \textbf{0.486} \\
MT3-art & 0.259 & 0.402 & 0.269 & 0.414 & \underline{0.284} & 0.441 & \textbf{0.301} & \textbf{0.466} & 0.277 & \underline{0.442} \\
MT3-infra & 0.619 & 0.755 & \underline{0.658} & 0.786 & 0.655 & \underline{0.797} & \textbf{0.684} & \textbf{0.821} & 0.626 & 0.771 \\
MT4-sci & 0.274 & 0.449 & 0.283 & 0.451 & 0.290 & 0.460 & \underline{0.301} & \underline{0.463} & \textbf{0.318} & \textbf{0.488} \\
MT4-health & 0.624 & 0.737 & 0.627 & 0.762 & \underline{0.677} & 0.775 & \textbf{0.680} & \textbf{0.780} & 0.625 & \underline{0.776} \\
Metafam & 0.238 & 0.644 & 0.344 & 0.829 & 0.341 & 0.815 & \underline{0.476} & \underline{0.935} & \textbf{0.964} & \textbf{1.000} \\
FBNELL & 0.485 & 0.652 & 0.468 & 0.664 & 0.473 & 0.660 & \underline{0.502} & \textbf{0.700} & \textbf{0.503} & \underline{0.684} \\
\midrule
FB-v1 & 0.498 & 0.656 & 0.503 & 0.692 & \underline{0.515} & 0.682 & 0.500 & \underline{0.697} & \textbf{0.534} & \textbf{0.724} \\
FB-v2 & 0.512 & 0.700 & 0.511 & 0.716 & 0.525 & \underline{0.730} & \textbf{0.535} & \textbf{0.737} & \underline{0.528} & \textbf{0.737} \\
FB-v3 & 0.491 & 0.654 & 0.500 & \textbf{0.692} & \underline{0.501} & 0.669 & \textbf{0.511} & \underline{0.685} & 0.494 & 0.679 \\
FB-v4 & 0.486 & 0.677 & 0.487 & 0.677 & \underline{0.493} & 0.687 & \textbf{0.505} & \textbf{0.702} & 0.480 & \underline{0.698} \\
WN-v1 & 0.648 & 0.768 & 0.682 & 0.778 & \textbf{0.699} & \underline{0.791} & \underline{0.698} & \textbf{0.803} & 0.680 & 0.780 \\
WN-v2 & 0.663 & 0.765 & 0.663 & 0.771 & \underline{0.678} & \underline{0.781} & \textbf{0.696} & \textbf{0.790} & 0.677 & 0.775 \\
WN-v3 & 0.376 & 0.476 & 0.420 & 0.538 & 0.418 & 0.541 & \textbf{0.467} & \textbf{0.608} & \underline{0.451} & \underline{0.585} \\
WN-v4 & 0.611 & 0.705 & 0.640 & 0.718 & \underline{0.648} & \underline{0.723} & \textbf{0.653} & \textbf{0.729} & 0.630 & 0.715 \\
NL-v1 & 0.785 & \textbf{0.913} & 0.674 & 0.871 & \textbf{0.806} & \underline{0.898} & 0.658 & 0.863 & \underline{0.799} & 0.883 \\
NL-v2 & 0.526 & 0.707 & 0.564 & 0.769 & 0.569 & 0.768 & \textbf{0.588} & \textbf{0.797} & \underline{0.572} & \underline{0.790} \\
NL-v3 & 0.515 & 0.702 & 0.533 & 0.724 & 0.558 & 0.743 & \textbf{0.590} & \textbf{0.783} & \underline{0.573} & \underline{0.782} \\
NL-v4 & 0.479 & 0.712 & 0.503 & 0.711 & \underline{0.538} & \underline{0.765} & \textbf{0.555} & \textbf{0.786} & 0.518 & 0.761 \\
HM 1k & 0.059 & 0.092 & 0.063 & 0.097 & \textbf{0.072} & \textbf{0.128} & \underline{0.069} & \underline{0.119} & 0.059 & \underline{0.119} \\
HM 3k & 0.037 & 0.077 & 0.055 & 0.084 & \textbf{0.069} & \textbf{0.119} & \underline{0.067} & \underline{0.118} & 0.059 & 0.111 \\
HM 5k & 0.034 & 0.071 & 0.050 & 0.073 & \underline{0.062} & 0.110 & \textbf{0.064} & \textbf{0.116} & 0.059 & \underline{0.115} \\
Indigo-BM & \textbf{0.440} & \textbf{0.648} & 0.426 & 0.637 & \underline{0.436} & \underline{0.645} & 0.423 & 0.638 & 0.409 & 0.612 \\
ILPC Small & 0.302 & 0.443 & 0.295 & 0.444 & 0.303 & 0.455 & \textbf{0.309} & \underline{0.459} & \underline{0.305} & \textbf{0.462} \\
ILPC Large & 0.290 & 0.424 & 0.285 & 0.415 & 0.307 & 0.428 & \textbf{0.318} & \textbf{0.438} & \underline{0.308} & \underline{0.430} \\
\midrule
NELL995 & 0.406 & 0.543 & 0.491 & 0.623 & 0.472 & 0.629 & \underline{0.494} & \textbf{0.655} & \textbf{0.525} & \underline{0.649} \\
NELL23k & 0.239 & 0.408 & 0.220 & 0.384 & \textbf{0.290} & \textbf{0.497} & 0.233 & 0.398 & \underline{0.266} & \underline{0.438} \\
WDsinger & 0.382 & 0.498 & 0.397 & 0.514 & \textbf{0.511} & \textbf{0.609} & \underline{0.410} & \underline{0.528} & 0.400 & 0.526 \\
ConceptNet100k & 0.082 & 0.162 & 0.019 & 0.037 & 0.193 & 0.345 & \underline{0.248} & \underline{0.453} & \textbf{0.282} & \textbf{0.463} \\
CoDEx-S & \underline{0.472} & \underline{0.667} & \textbf{0.474} & \textbf{0.670} & \underline{0.472} & \textbf{0.670} & 0.441 & 0.644 & 0.386 & 0.629 \\
CoDEx-L & 0.338 & \textbf{0.469} & \underline{0.339} & \textbf{0.469} & 0.335 & \textbf{0.469} & \textbf{0.342} & \underline{0.464} & 0.309 & 0.435 \\
YAGO3-10 & \underline{0.451} & 0.615 & 0.441 & 0.607 & 0.409 & 0.627 & 0.414 & \textbf{0.674} & \textbf{0.504} & \underline{0.670} \\
AristoV4 & 0.182 & 0.282 & OOM & OOM & 0.181 & 0.286 & \textbf{0.308} & \textbf{0.443} & \underline{0.222} & \underline{0.350} \\
DBpedia100k & 0.398 & 0.576 & OOM & OOM & \underline{0.426} & \underline{0.603} & \textbf{0.450} & \textbf{0.627} & 0.371 & 0.558 \\
Hetionet & \underline{0.257} & 0.379 & 0.256 & \underline{0.383} & \textbf{0.279} & \textbf{0.420} & 0.246 & 0.371 & 0.182 & 0.308 \\
FB15K237(10) & \underline{0.248} & 0.398 & 0.236 & 0.384 & 0.246 & 0.393 & 0.246 & \underline{0.402} & \textbf{0.261} & \textbf{0.419} \\
FB15K237(20) & 0.272 & 0.436 & 0.259 & 0.422 & 0.269 & 0.430 & \underline{0.273} & \underline{0.444} & \textbf{0.280} & \textbf{0.452} \\
FB15K237(50) & \textbf{0.324} & \textbf{0.526} & 0.312 & 0.508 & 0.321 & \underline{0.521} & 0.319 & 0.518 & \underline{0.322} & 0.520 \\
\bottomrule
\end{tabular}
\end{table}

\begin{table}[t]
\centering
\small
    \caption{Finetuned entity prediction results on 57 KG datasets.}
\begin{tabular}{lcccccccccc}
\toprule
\label{tb:fe}
\setlength{\tabcolsep}{0.5em}
 & \multicolumn{2}{c}{\ultra} & \multicolumn{2}{c}{\motif} & \multicolumn{2}{c}{\trix} & \multicolumn{2}{c}{\flock} & \multicolumn{2}{c}{\ours} \\
\cmidrule(lr){2-3} \cmidrule(lr){4-5} \cmidrule(lr){6-7} \cmidrule(lr){8-9} \cmidrule(lr){10-11}
& \mrr & \hten & \mrr & \hten & \mrr & \hten & \mrr & \hten & \mrr & \hten \\
\midrule
FB-25 & 0.383 & 0.635 & 0.388 & 0.635 & 0.393 & \underline{0.650} & \textbf{0.405} & \textbf{0.666} & \underline{0.397} & \textbf{0.666} \\
FB-50 & 0.334 & 0.538 & 0.340 & 0.544 & 0.334 & 0.547 & \textbf{0.357} & \textbf{0.570} & \underline{0.349} & \underline{0.569} \\
FB-75 & 0.400 & 0.598 & 0.399 & 0.607 & 0.401 & 0.611 & \textbf{0.425} & \textbf{0.630} & \underline{0.414} & \underline{0.629} \\
FB-100 & 0.444 & 0.643 & 0.439 & 0.642 & 0.436 & 0.633 & \textbf{0.460} & \textbf{0.668} & \underline{0.452} & \underline{0.662} \\
WK-25 & \textbf{0.321} & \textbf{0.535} & \underline{0.317} & 0.505 & 0.300 & 0.493 & 0.298 & 0.506 & 0.313 & \underline{0.533} \\
WK-50 & 0.140 & 0.280 & 0.160 & 0.304 & \underline{0.166} & \underline{0.313} & 0.127 & 0.260 & \textbf{0.167} & \textbf{0.319} \\
WK-75 & 0.380 & 0.530 & 0.371 & 0.535 & 0.368 & 0.513 & \textbf{0.405} & \underline{0.556} & \underline{0.403} & \textbf{0.562} \\
WK-100 & 0.168 & 0.286 & 0.173 & 0.284 & \underline{0.188} & 0.299 & 0.187 & \underline{0.306} & \textbf{0.192} & \textbf{0.324} \\
NL-0 & 0.329 & 0.551 & 0.328 & 0.556 & 0.385 & 0.549 & \underline{0.418} & \underline{0.619} & \textbf{0.423} & \textbf{0.655} \\
NL-25 & \underline{0.407} & \underline{0.596} & 0.390 & 0.580 & 0.377 & 0.589 & 0.405 & \textbf{0.626} & \textbf{0.415} & \textbf{0.626} \\
NL-50 & \underline{0.418} & \underline{0.595} & 0.414 & 0.573 & 0.405 & 0.555 & 0.391 & 0.562 & \textbf{0.443} & \textbf{0.623} \\
NL-75 & \underline{0.374} & \underline{0.570} & 0.360 & 0.548 & 0.351 & 0.525 & 0.344 & 0.544 & \textbf{0.385} & \textbf{0.598} \\
NL-100 & 0.458 & 0.684 & 0.464 & 0.682 & 0.482 & 0.691 & \underline{0.486} & \underline{0.714} & \textbf{0.507} & \textbf{0.721} \\
MT1-tax & 0.330 & 0.459 & \underline{0.416} & \underline{0.522} & 0.397 & 0.508 & 0.413 & 0.497 & \textbf{0.448} & \textbf{0.527} \\
MT1-health & 0.380 & 0.467 & 0.385 & 0.473 & 0.376 & 0.457 & \textbf{0.394} & \textbf{0.493} & \underline{0.389} & \underline{0.484} \\
MT2-org & 0.104 & 0.170 & \underline{0.106} & 0.170 & 0.098 & 0.162 & \textbf{0.107} & \underline{0.174} & 0.104 & \textbf{0.175} \\
MT2-sci & 0.311 & 0.451 & 0.326 & 0.520 & 0.331 & \underline{0.526} & \underline{0.366} & 0.525 & \textbf{0.409} & \textbf{0.551} \\
MT3-art & 0.306 & \underline{0.473} & \underline{0.315} & 0.469 & 0.289 & 0.441 & \textbf{0.330} & \textbf{0.483} & 0.291 & 0.454 \\
MT3-infra & 0.657 & 0.807 & \underline{0.683} & \underline{0.827} & 0.672 & 0.810 & \textbf{0.709} & \textbf{0.838} & 0.675 & 0.820 \\
MT4-sci & 0.303 & 0.478 & 0.309 & \underline{0.483} & 0.305 & 0.482 & \underline{0.324} & \textbf{0.509} & \textbf{0.331} & \textbf{0.509} \\
MT4-health & \underline{0.704} & 0.785 & 0.703 & \underline{0.787} & 0.702 & 0.785 & \textbf{0.711} & \textbf{0.790} & 0.687 & 0.777 \\
Metafam & \underline{0.997} & \textbf{1.000} & \textbf{1.000} & \textbf{1.000} & \underline{0.997} & \textbf{1.000} & 0.992 & \textbf{1.000} & \textbf{1.000} & \textbf{1.000} \\
FBNELL & 0.481 & 0.661 & 0.481 & 0.664 & 0.478 & 0.655 & \textbf{0.531} & \textbf{0.714} & \underline{0.508} & \underline{0.708} \\
\midrule
FB-v1 & 0.509 & 0.670 & 0.530 & \underline{0.702} & 0.515 & 0.682 & \underline{0.549} & \textbf{0.721} & \textbf{0.552} & \textbf{0.721} \\
FB-v2 & 0.524 & 0.710 & \textbf{0.557} & 0.744 & 0.525 & 0.730 & \underline{0.553} & \textbf{0.754} & 0.548 & \underline{0.750} \\
FB-v3 & 0.504 & 0.663 & \underline{0.519} & 0.684 & 0.501 & 0.669 & \textbf{0.528} & \textbf{0.696} & 0.517 & \underline{0.689} \\
FB-v4 & 0.496 & 0.684 & \underline{0.508} & \textbf{0.702} & 0.493 & \underline{0.687} & \textbf{0.510} & \textbf{0.702} & 0.495 & \textbf{0.702} \\
WN-v1 & 0.685 & 0.793 & 0.703 & \underline{0.806} & 0.705 & 0.798 & \textbf{0.715} & \textbf{0.811} & \underline{0.706} & 0.803 \\
WN-v2 & 0.679 & 0.779 & 0.680 & 0.781 & 0.682 & 0.780 & \textbf{0.702} & \underline{0.795} & \underline{0.701} & \textbf{0.806} \\
WN-v3 & 0.411 & 0.546 & \underline{0.466} & \underline{0.590} & 0.425 & 0.543 & \textbf{0.494} & \textbf{0.627} & 0.454 & 0.588 \\
WN-v4 & 0.614 & 0.720 & 0.659 & 0.733 & 0.650 & 0.722 & \textbf{0.665} & \underline{0.741} & \underline{0.662} & \textbf{0.750} \\
NL-v1 & 0.757 & 0.878 & 0.712 & 0.873 & \textbf{0.804} & \underline{0.899} & \underline{0.762} & \textbf{0.928} & \textbf{0.804} & 0.871 \\
NL-v2 & 0.575 & 0.761 & 0.566 & 0.765 & 0.571 & 0.764 & \textbf{0.612} & \textbf{0.806} & \underline{0.593} & \underline{0.801} \\
NL-v3 & 0.563 & 0.755 & 0.580 & 0.764 & 0.571 & 0.759 & \textbf{0.606} & \textbf{0.803} & \underline{0.587} & \underline{0.791} \\
NL-v4 & 0.469 & 0.733 & 0.507 & 0.740 & \underline{0.551} & 0.772 & \textbf{0.572} & \textbf{0.801} & 0.514 & \underline{0.775} \\
HM 1k & 0.042 & 0.100 & 0.067 & 0.107 & \textbf{0.072} & \underline{0.128} & \underline{0.071} & \textbf{0.153} & 0.057 & 0.113 \\
HM 3k & 0.030 & 0.090 & 0.054 & 0.103 & \textbf{0.069} & \underline{0.119} & \underline{0.067} & \textbf{0.153} & 0.048 & 0.093 \\
HM 5k & 0.025 & 0.068 & 0.049 & 0.091 & \textbf{0.074} & \underline{0.118} & \underline{0.061} & \textbf{0.130} & 0.053 & 0.103 \\
Indigo-BM & \underline{0.432} & \underline{0.639} & 0.426 & 0.635 & \textbf{0.436} & \textbf{0.645} & 0.418 & 0.633 & 0.400 & 0.600 \\
ILPC Small & 0.303 & 0.453 & 0.302 & 0.449 & 0.303 & \underline{0.455} & \underline{0.305} & 0.454 & \textbf{0.311} & \textbf{0.467} \\
ILPC Large & 0.308 & 0.431 & 0.307 & \underline{0.432} & 0.310 & 0.431 & \textbf{0.320} & \textbf{0.441} & \underline{0.319} & \textbf{0.441} \\
\midrule
NELL995 & 0.509 & 0.660 & 0.514 & 0.655 & 0.506 & 0.648 & \underline{0.531} & \textbf{0.665} & \textbf{0.542} & \underline{0.663} \\
NELL23k & 0.268 & 0.450 & 0.256 & 0.441 & \textbf{0.306} & \textbf{0.536} & \underline{0.280} & \underline{0.465} & 0.277 & 0.455 \\
WDsinger & 0.417 & 0.526 & 0.423 & 0.532 & \textbf{0.502} & \textbf{0.620} & \underline{0.435} & \underline{0.543} & 0.419 & 0.536 \\
ConceptNet100k & 0.310 & 0.529 & N/A & N/A & \underline{0.340} & \underline{0.564} & \textbf{0.352} & \textbf{0.580} & 0.319 & 0.517 \\
CoDEx-S & \textbf{0.490} & \textbf{0.686} & \textbf{0.490} & \underline{0.680} & \underline{0.484} & 0.676 & 0.463 & 0.644 & 0.406 & 0.648 \\
CoDEx-L & 0.343 & 0.478 & \textbf{0.355} & \textbf{0.489} & \underline{0.348} & \underline{0.481} & 0.342 & 0.467 & 0.327 & 0.456 \\
YAGO3-10 & 0.557 & \underline{0.710} & \textbf{0.603} & \textbf{0.735} & 0.541 & 0.702 & 0.552 & 0.700 & \underline{0.571} & 0.708 \\
AristoV4 & 0.343 & 0.496 & OOM & OOM & \underline{0.345} & \underline{0.499} & \textbf{0.383} & \textbf{0.523} & 0.262 & 0.404 \\
DBpedia100k & 0.436 & 0.603 & OOM & OOM & \underline{0.457} & \underline{0.619} & \textbf{0.470} & \textbf{0.623} & 0.431 & 0.598 \\
Hetionet & \underline{0.399} & \underline{0.538} & \textbf{0.446} & \textbf{0.575} & 0.394 & 0.534 & 0.314 & 0.465 & 0.261 & 0.403 \\
FB15K237(10) & \underline{0.254} & 0.411 & \underline{0.254} & 0.411 & 0.253 & 0.408 & \textbf{0.260} & \textbf{0.420} & \textbf{0.260} & \underline{0.417} \\
FB15K237(20) & 0.274 & 0.445 & 0.273 & 0.444 & 0.273 & 0.441 & \textbf{0.284} & \textbf{0.459} & \underline{0.282} & \underline{0.453} \\
FB15K237(50) & \underline{0.325} & \textbf{0.528} & 0.323 & 0.523 & 0.322 & 0.522 & 0.317 & 0.517 & \textbf{0.328} & \underline{0.524} \\
\midrule
FB15K237 & \textbf{0.368} & \textbf{0.564} & 0.336 & 0.532 &\underline{0.366} & \underline{0.559} & 0.343 & 0.532 & 0.330 & 0.516 \\
WN18RR & 0.480 & 0.614 & 0.507 & 0.609 & 0.514 & 0.611 & \textbf{0.550} & \textbf{0.656} & \underline{0.524} & \underline{0.629}\\
CoDEx-M & \textbf{0.372} & \textbf{0.525} & 0.357 & 0.509 & \underline{0.365} & \underline{0.521} & 0.351 & 0.496 & 0.332 & 0.484 \\
\bottomrule
\end{tabular}
\end{table}

\begin{table}[t]
\centering
\small
    \caption{Zero-shot relation prediction results on 54 KG datasets.}
\begin{tabular}{lcccccccc}
\toprule
\label{tb:zr}
\setlength{\tabcolsep}{0.5em}
 & \multicolumn{2}{c}{\ultra} & \multicolumn{2}{c}{\trix} & \multicolumn{2}{c}{\flock} & \multicolumn{2}{c}{\ours} \\
\cmidrule(lr){2-3} \cmidrule(lr){4-5} \cmidrule(lr){6-7} \cmidrule(lr){8-9}
& \mrr & \hone & \mrr & \hone & \mrr & \hone & \mrr & \hone \\
\midrule
FB-25 & 0.687 & 0.565 & 0.805 & 0.724 & \underline{0.895} & \underline{0.839} & \textbf{0.944} & \textbf{0.910} \\
FB-50 & 0.696 & 0.575 & 0.780 & 0.699 & \underline{0.880} & \underline{0.820} & \textbf{0.925} & \textbf{0.882} \\
FB-75 & 0.698 & 0.555 & 0.822 & 0.747 & \underline{0.903} & \underline{0.844} & \textbf{0.948} & \textbf{0.915} \\
FB-100 & 0.830 & 0.728 & 0.921 & 0.880 & \underline{0.962} & \underline{0.938} & \textbf{0.978} & \textbf{0.965} \\
WK-25 & 0.857 & 0.760 & 0.881 & 0.823 & \textbf{0.952} & \textbf{0.929} & \underline{0.949} & \underline{0.924} \\
WK-50 & 0.865 & 0.793 & 0.868 & 0.818 & \underline{0.921} & \underline{0.882} & \textbf{0.930} & \textbf{0.886} \\
WK-75 & 0.911 & 0.875 & 0.916 & 0.883 & \underline{0.962} & \underline{0.944} & \textbf{0.966} & \textbf{0.948} \\
WK-100 & 0.887 & 0.812 & 0.907 & 0.869 & \textbf{0.963} & \textbf{0.937} & \underline{0.956} & \underline{0.926} \\
NL-0 & 0.632 & 0.502 & 0.658 & 0.519 & \underline{0.714} & \underline{0.574} & \textbf{0.793} & \textbf{0.705} \\
NL-25 & 0.688 & 0.562 & \underline{0.742} & 0.614 & 0.729 & \underline{0.632} & \textbf{0.842} & \textbf{0.769} \\
NL-50 & 0.680 & 0.569 & 0.755 & 0.636 & \underline{0.813} & \underline{0.728} & \textbf{0.868} & \textbf{0.808} \\
NL-75 & 0.795 & 0.692 & 0.788 & 0.699 & \underline{0.833} & \underline{0.756} & \textbf{0.881} & \textbf{0.834} \\
NL-100 & 0.743 & 0.564 & 0.884 & 0.796 & \underline{0.939} & \underline{0.889} & \textbf{0.966} & \textbf{0.939} \\
MT1-tax & \underline{0.985} & \underline{0.976} & 0.975 & 0.958 & \textbf{0.998} & \textbf{0.997} & \textbf{0.998} & \textbf{0.997} \\
MT1-health & 0.721 & 0.561 & 0.973 & 0.949 & \underline{0.991} & \underline{0.983} & \textbf{0.992} & \textbf{0.985} \\
MT2-org & 0.974 & 0.951 & \underline{0.986} & 0.973 & \textbf{0.991} & \textbf{0.984} & \textbf{0.991} & \underline{0.983} \\
MT2-sci & 0.976 & 0.961 & 0.964 & 0.941 & \textbf{0.995} & \textbf{0.992} & \underline{0.988} & \underline{0.980} \\
MT3-art & 0.881 & 0.798 & 0.885 & 0.825 & \textbf{0.944} & \textbf{0.907} & \underline{0.943} & \underline{0.906} \\
MT3-infra & 0.962 & 0.935 & 0.940 & 0.905 & \underline{0.989} & \underline{0.980} & \textbf{0.992} & \textbf{0.987} \\
MT4-sci & 0.933 & 0.891 & 0.966 & 0.944 & \underline{0.974} & \underline{0.957} & \textbf{0.976} & \textbf{0.960} \\
MT4-health & 0.826 & 0.719 & 0.937 & 0.898 & \underline{0.990} & \underline{0.983} & \textbf{0.993} & \textbf{0.989} \\
Metafam & 0.124 & 0.000 & 0.291 & 0.011 & \underline{0.490} & \underline{0.223} & \textbf{0.866} & \textbf{0.755} \\
FBNELL & 0.700 & 0.564 & 0.726 & 0.605 & \underline{0.833} & \underline{0.737} & \textbf{0.897} & \textbf{0.832} \\
\midrule
FB-v1 & 0.646 & 0.523 & 0.705 & 0.599 & \underline{0.814} & \underline{0.723} & \textbf{0.894} & \textbf{0.839} \\
FB-v2 & 0.695 & 0.570 & 0.713 & 0.590 & \underline{0.847} & \underline{0.761} & \textbf{0.929} & \textbf{0.886} \\
FB-v3 & 0.679 & 0.553 & 0.742 & 0.644 & \underline{0.860} & \underline{0.780} & \textbf{0.929} & \textbf{0.887} \\
FB-v4 & 0.638 & 0.488 & 0.766 & 0.665 & \underline{0.873} & \underline{0.799} & \textbf{0.936} & \textbf{0.895} \\
WN-v1 & 0.836 & 0.740 & 0.792 & 0.613 & \underline{0.924} & \underline{0.858} & \textbf{0.936} & \textbf{0.887} \\
WN-v2 & 0.853 & 0.790 & 0.764 & 0.572 & \underline{0.924} & \underline{0.863} & \textbf{0.932} & \textbf{0.878} \\
WN-v3 & 0.707 & 0.577 & 0.741 & 0.568 & \textbf{0.937} & \textbf{0.888} & \underline{0.931} & \underline{0.881} \\
WN-v4 & 0.860 & 0.803 & 0.764 & 0.570 & \textbf{0.937} & \textbf{0.886} & \underline{0.936} & \underline{0.883} \\
NL-v1 & 0.636 & 0.358 & 0.657 & 0.453 & \underline{0.862} & \underline{0.731} & \textbf{0.945} & \textbf{0.891} \\
NL-v2 & 0.742 & 0.652 & 0.780 & 0.696 & \underline{0.893} & \underline{0.855} & \textbf{0.919} & \textbf{0.886} \\
NL-v3 & 0.669 & 0.544 & 0.725 & 0.612 & \underline{0.815} & \underline{0.731} & \textbf{0.901} & \textbf{0.850} \\
NL-v4 & 0.606 & 0.489 & 0.794 & 0.691 & \underline{0.868} & \underline{0.807} & \textbf{0.924} & \textbf{0.833} \\
HM 1k & 0.626 & 0.447 & 0.663 & 0.414 & \underline{0.687} & \underline{0.500} & \textbf{0.802} & \textbf{0.660} \\
HM 3k & 0.592 & 0.439 & 0.664 & 0.418 & \underline{0.714} & \underline{0.549} & \textbf{0.852} & \textbf{0.751} \\
HM 5k & 0.605 & 0.452 & 0.672 & 0.428 & \underline{0.746} & \underline{0.593} & \textbf{0.854} & \textbf{0.749} \\
Indigo-BM & 0.681 & 0.559 & 0.852 & 0.765 & \underline{0.956} & \underline{0.921} & \textbf{0.964} & \textbf{0.936} \\
ILPC Small & 0.905 & 0.843 & 0.919 & 0.872 & \underline{0.955} & \underline{0.921} & \textbf{0.958} & \textbf{0.925} \\
ILPC Large & 0.875 & 0.799 & 0.894 & 0.829 & \underline{0.948} & \underline{0.908} & \textbf{0.950} & \textbf{0.914} \\
\midrule
NELL995 & 0.583 & 0.437 & 0.578 & 0.457 & \underline{0.684} & \underline{0.555} & \textbf{0.821} & \textbf{0.733} \\
NELL23k & 0.669 & 0.548 & 0.756 & 0.657 & \underline{0.831} & \underline{0.762} & \textbf{0.877} & \textbf{0.820} \\
WDsinger & 0.668 & 0.546 & 0.720 & 0.621 & \underline{0.823} & \underline{0.738} & \textbf{0.855} & \textbf{0.770} \\
ConceptNet100k & 0.181 & 0.083 & 0.650 & 0.469 & \underline{0.795} & \underline{0.658} & \textbf{0.851} & \textbf{0.766} \\
CoDEx-S & 0.900 & 0.820 & 0.961 & 0.935 & \underline{0.982} & \underline{0.970} & \textbf{0.984} & \textbf{0.972} \\
CoDEx-L & 0.892 & 0.824 & 0.902 & 0.837 & \textbf{0.973} & \textbf{0.950} & \underline{0.960} & \underline{0.928} \\
YAGO3-10 & 0.646 & 0.403 & 0.783 & 0.598 & \textbf{0.971} & \textbf{0.943} & \underline{0.968} & \underline{0.940} \\
AristoV4 & 0.254 & 0.201 & 0.389 & 0.265 & \textbf{0.597} & \textbf{0.496} & \underline{0.481} & \underline{0.383} \\
DBpedia100k & 0.650 & 0.509 & 0.717 & 0.582 & \textbf{0.919} & \textbf{0.861} & \underline{0.893} & \underline{0.828} \\
Hetionet & 0.634 & 0.524 & 0.809 & 0.707 & \underline{0.940} & \underline{0.890} & \textbf{0.959} & \textbf{0.922} \\
FB15K237(10) & 0.688 & 0.550 & 0.795 & 0.711 & \underline{0.918} & \underline{0.876} & \textbf{0.939} & \textbf{0.905} \\
FB15K237(20) & 0.695 & 0.558 & 0.834 & 0.758 & \underline{0.952} & \underline{0.923} & \textbf{0.959} & \textbf{0.935} \\
FB15K237(50) & 0.717 & 0.591 & 0.876 & 0.812 & \underline{0.968} & \underline{0.946} & \textbf{0.974} & \textbf{0.956} \\
\bottomrule
\end{tabular}
\end{table}

\begin{table}[t]
\centering
\small
    \caption{Finetuned relation prediction results on 57 KG datasets.}
\begin{tabular}{lcccccccc}
\toprule
\label{tb:fr}
\setlength{\tabcolsep}{0.5em}
 & \multicolumn{2}{c}{\ultra} & \multicolumn{2}{c}{\trix} & \multicolumn{2}{c}{\flock} & \multicolumn{2}{c}{\ours} \\
\cmidrule(lr){2-3} \cmidrule(lr){4-5} \cmidrule(lr){6-7} \cmidrule(lr){8-9} 
& \mrr & \hone & \mrr & \hone & \mrr & \hone & \mrr & \hone \\
\midrule
FB-25 & 0.684 & 0.563 & 0.805 & 0.724 & \underline{0.909} & \underline{0.857} & \textbf{0.947} & \textbf{0.915} \\
FB-50 & 0.696 & 0.575 & 0.780 & 0.699 & \underline{0.881} & \underline{0.820} & \textbf{0.932} & \textbf{0.890} \\
FB-75 & 0.754 & 0.638 & 0.822 & 0.699 & \underline{0.911} & \underline{0.854} & \textbf{0.953} & \textbf{0.924} \\
FB-100 & 0.851 & 0.769 & 0.921 & 0.880 & \underline{0.965} & \underline{0.939} & \textbf{0.981} & \textbf{0.969} \\
WK-25 & 0.897 & 0.834 & 0.905 & 0.860 & \textbf{0.968} & \textbf{0.954} & \underline{0.948} & \underline{0.914} \\
WK-50 & 0.865 & 0.793 & 0.881 & 0.840 & \underline{0.925} & \underline{0.876} & \textbf{0.940} & \textbf{0.902} \\
WK-75 & 0.911 & 0.875 & 0.937 & 0.910 & \underline{0.965} & \underline{0.948} & \textbf{0.967} & \textbf{0.949} \\
WK-100 & 0.924 & 0.879 & 0.916 & 0.885 & \textbf{0.970} & \textbf{0.946} & \underline{0.962} & \underline{0.936} \\
NL-0 & 0.632 & 0.502 & 0.655 & 0.518 & \underline{0.731} & \underline{0.602} & \textbf{0.801} & \textbf{0.712} \\
NL-25 & 0.737 & 0.622 & 0.709 & 0.606 & \underline{0.757} & \underline{0.634} & \textbf{0.856} & \textbf{0.790} \\
NL-50 & 0.808 & 0.704 & 0.774 & 0.683 & \underline{0.814} & \underline{0.721} & \textbf{0.879} & \textbf{0.823} \\
NL-75 & 0.795 & 0.678 & 0.790 & 0.671 & \underline{0.848} & \underline{0.774} & \textbf{0.891} & \textbf{0.845} \\
NL-100 & 0.803 & 0.678 & 0.885 & 0.793 & \underline{0.937} & \underline{0.887} & \textbf{0.968} & \textbf{0.946} \\
MT1-tax & 0.990 & 0.984 & 0.995 & 0.990 & \textbf{0.999} & \textbf{0.998} & \underline{0.998} & \underline{0.996} \\
MT1-health & 0.929 & 0.867 & \underline{0.973} & 0.949 & \textbf{0.994} & \underline{0.988} & \textbf{0.994} & \textbf{0.989} \\
MT2-org & 0.981 & 0.963 & 0.987 & 0.978 & \textbf{0.994} & \textbf{0.988} & \underline{0.992} & \underline{0.985} \\
MT2-sci & 0.977 & 0.961 & \underline{0.990} & \underline{0.984} & \textbf{0.995} & \textbf{0.992} & \underline{0.990} & 0.982 \\
MT3-art & 0.907 & 0.851 & 0.887 & 0.828 & \underline{0.950} & \underline{0.916} & \textbf{0.951} & \textbf{0.917} \\
MT3-infra & 0.966 & 0.947 & 0.970 & 0.952 & \textbf{0.996} & \textbf{0.993} & \underline{0.994} & \underline{0.989} \\
MT4-sci & 0.954 & 0.929 & 0.972 & 0.952 & \textbf{0.983} & \textbf{0.968} & \underline{0.981} & \underline{0.967} \\
MT4-health & 0.951 & 0.919 & 0.986 & 0.979 & \textbf{0.995} & \textbf{0.991} & \underline{0.993} & \underline{0.989} \\
Metafam & 0.368 & 0.112 & 0.265 & 0.024 & \textbf{0.997} & \textbf{0.995} & \underline{0.995} & \underline{0.989} \\
FBNELL & 0.720 & 0.576 & 0.766 & 0.639 & \underline{0.879} & \underline{0.801} & \textbf{0.904} & \textbf{0.846} \\
\midrule
FB-v1 & 0.650 & 0.513 & 0.705 & 0.599 & \underline{0.855} & \underline{0.766} & \textbf{0.907} & \textbf{0.854} \\
FB-v2 & 0.675 & 0.547 & 0.713 & 0.590 & \underline{0.887} & \underline{0.812} & \textbf{0.937} & \textbf{0.894} \\
FB-v3 & 0.677 & 0.556 & 0.742 & 0.644 & \underline{0.879} & \underline{0.810} & \textbf{0.939} & \textbf{0.899} \\
FB-v4 & 0.690 & 0.560 & 0.766 & 0.665 & \underline{0.884} & \underline{0.807} & \textbf{0.939} & \textbf{0.896} \\
WN-v1 & 0.844 & 0.754 & 0.776 & 0.591 & \underline{0.926} & \underline{0.879} & \textbf{0.959} & \textbf{0.930} \\
WN-v2 & 0.834 & 0.766 & 0.765 & 0.574 & \underline{0.927} & \underline{0.869} & \textbf{0.951} & \textbf{0.911} \\
WN-v3 & 0.707 & 0.577 & 0.756 & 0.594 & \textbf{0.950} & \textbf{0.911} & \underline{0.936} & \underline{0.887} \\
WN-v4 & 0.861 & 0.795 & 0.804 & 0.651 & \underline{0.943} & \underline{0.898} & \textbf{0.962} & \textbf{0.932} \\
NL-v1 & 0.719 & 0.504 & 0.590 & 0.341 & \underline{0.883} & \underline{0.766} & \textbf{0.938} & \textbf{0.876} \\
NL-v2 & 0.668 & 0.549 & 0.811 & 0.740 & \underline{0.911} & \underline{0.870} & \textbf{0.925} & \textbf{0.890} \\
NL-v3 & 0.646 & 0.484 & 0.757 & 0.643 & \underline{0.868} & \underline{0.795} & \textbf{0.906} & \textbf{0.855} \\
NL-v4 & 0.570 & 0.412 & 0.822 & 0.735 & \underline{0.906} & \underline{0.849} & \textbf{0.928} & \textbf{0.886} \\
HM 1k & 0.626 & 0.447 & 0.663 & 0.414 & \underline{0.756} & \underline{0.561} & \textbf{0.810} & \textbf{0.679} \\
HM 3k & 0.592 & 0.439 & 0.664 & 0.418 & \underline{0.790} & \underline{0.623} & \textbf{0.825} & \textbf{0.712} \\
HM 5k & 0.605 & 0.452 & 0.672 & 0.428 & \underline{0.744} & \underline{0.591} & \textbf{0.829} & \textbf{0.718} \\
Indigo-BM & 0.726 & 0.614 & 0.835 & 0.746 & \underline{0.946} & \underline{0.903} & \textbf{0.964} & \textbf{0.935} \\
ILPC Small & 0.922 & 0.876 & 0.919 & 0.872 & \underline{0.953} & \underline{0.918} & \textbf{0.960} & \textbf{0.928} \\
ILPC Large & 0.875 & 0.799 & 0.894 & 0.829 & \underline{0.953} & \underline{0.915} & \textbf{0.960} & \textbf{0.927} \\
\midrule
NELL995 & 0.630 & 0.513 & 0.578 & 0.457 & \underline{0.713} & \underline{0.584} & \textbf{0.842} & \textbf{0.758} \\
NELL23k & 0.688 & 0.571 & 0.755 & 0.658 & \underline{0.869} & \underline{0.805} & \textbf{0.889} & \textbf{0.827} \\
WDsinger & 0.730 & 0.603 & 0.721 & 0.627 & \underline{0.885} & \underline{0.815} & \textbf{0.912} & \textbf{0.857} \\
ConceptNet100k & 0.612 & 0.488 & 0.712 & 0.551 & \underline{0.885} & \underline{0.813} & \textbf{0.897} & \textbf{0.829} \\
CoDEx-S & 0.942 & 0.900 & 0.964 & 0.943 & \underline{0.981} & \underline{0.967} & \textbf{0.985} & \textbf{0.975} \\
CoDEx-L & 0.907 & 0.850 & 0.908 & 0.845 & \textbf{0.973} & \textbf{0.950} & \underline{0.967} & \underline{0.940} \\
YAGO3-10 & 0.930 & 0.891 & 0.826 & 0.666 & \underline{0.970} & \underline{0.942} & \textbf{0.981} & \textbf{0.966} \\
AristoV4 & 0.254 & 0.201 & 0.498 & 0.381 & \textbf{0.651} & \textbf{0.547} & \underline{0.602} & \underline{0.493} \\
DBpedia100k & 0.650 & 0.509 & 0.780 & 0.665 & \underline{0.923} & \underline{0.869} & \textbf{0.937} & \textbf{0.895} \\
Hetionet & 0.737 & 0.646 & 0.922 & 0.862 & \underline{0.942} & \underline{0.897} & \textbf{0.962} & \textbf{0.929} \\
FB15K237(10) & 0.688 & 0.550 & 0.795 & 0.711 & \underline{0.940} & \underline{0.905} & \textbf{0.953} & \textbf{0.923} \\
FB15K237(20) & 0.695 & 0.558 & 0.846 & 0.778 & \underline{0.958} & \underline{0.931} & \textbf{0.966} & \textbf{0.943} \\
FB15K237(50) & 0.728 & 0.618 & 0.903 & 0.858 & \underline{0.970} & \underline{0.948} & \textbf{0.977} & \textbf{0.960} \\
\midrule
FB15K237 & 0.795 & 0.709 & 0.924 & 0.870 & \underline{0.976} & \underline{0.957} & \textbf{0.979} & \textbf{0.964} \\
WN18RR & 0.914 & 0.871 & 0.783 & 0.634 & \textbf{0.982} & \textbf{0.968} & \underline{0.978} & \underline{0.962}\\
CoDEx-M & 0.919 & 0.870 & \underline{0.931} & \underline{0.886} & \textbf{0.974} & \textbf{0.952} & \textbf{0.974} & \textbf{0.952} \\
\bottomrule
\end{tabular}
\end{table}

\begin{table}[t]

    \centering
    \small
    \caption{Per-KG encoding time of \ours on the 54 KGs used for zero-shot inference. We report the total time, in seconds, to compute entity and relation embeddings for 32 Monte Carlo samples.}
    \label{tb:encoding_time}
    \begin{tabular}{cccccc}
        \toprule
        FB-25 & FB-50 & FB-75 & FB-100 & WK-25 & WK-50 \\
        0.51 & 0.43 & 0.36 & 0.28 & 0.30 & 0.52 \\
        \midrule
        WK-75 & WK-100 & NL-0 & NL-25 & NL-50 & NL-75 \\
        0.26 & 0.65 & 0.31 & 0.28 & 0.27 & 0.29 \\
        \midrule
        NL-100 & MT1-tax & MT1-health & MT2-org & MT2-sci & MT3-art \\
        0.29 & 0.71 & 0.62 & 0.87 & 0.65 & 0.79 \\
        \midrule
        MT3-infra & MT4-sci & MT4-health & Metafam & FBNELL & FB-v1 \\
        0.74 & 0.56 & 0.64 & 0.29 & 0.43 & 0.31 \\
        \midrule
        FB-v2 & FB-v3 & FB-v4 & WN-v1 & WN-v2 & WN-v3 \\
        0.30 & 0.33 & 0.36 & 0.27 & 0.32 & 0.37 \\
        \midrule
        WN-v4 & NL-v1 & NL-v2 & NL-v3 & NL-v4 & HM 1k \\
        0.57 & 0.28 & 0.30 & 0.35 & 0.34 & 0.78 \\
        \midrule
        HM 3k & HM 5k & Indigo-BM & ILPC Small & ILPC Large & NELL995 \\
        1.28 & 1.55 & 4.34 & 0.65 & 2.14 & 4.28 \\
        \midrule
        NELL23k & WDsinger & ConceptNet100k & CoDEx-S & CoDEx-L & YAGO3-10 \\
        1.10 & 0.73 & 3.57 & 0.81 & 11.39 & 21.56 \\
        \midrule
        AristoV4 & DBpedia100k & Hetionet &
        FB15K237(10) & FB15K237(20) & FB15K237(50) \\
        5.24 & 12.44 & 77.40 & 0.87 & 1.29 & 2.59 \\
        \bottomrule
    \end{tabular}
\end{table}

\FloatBarrier

\section{Additional Analysis of \ours}  \label{app:add}

\begin{table}[ht]
    \centering
    \small
    \caption{Stability of \ours across three random seeds. Zero-shot MRRs for entity prediction (Ent.) and relation prediction (Rel.) on 54 KGs are reported.}
    \label{tb:seed}
    \begin{tabular}{lcccc}
        \toprule
         & Seed \#1 & Seed \#2 &  Seed \#3 & Mean$\pm$Std\\
         \midrule
         Ent. & 0.401 & 0.400 & 0.398 & 0.400$\pm$0.001\\
         Rel. & 0.919 & 0.921 & 0.924 & 0.921$\pm$0.002\\
        \bottomrule
    \end{tabular}
\end{table}

\begin{table}[ht]
    \centering
    \small
    \caption{Inference time across varying numbers of queries and zero-shot entity prediction MRR on YAGO3-10.}
    \label{tb:nq}
    \begin{tabular}{lcccccc}
        \toprule
         & 1 & 10 & 100 & 1,000 & 5,000 (Full) & MRR\\
         \midrule
         \ultra & 1 second & 1 second & 4 seconds & 29 seconds & 143 seconds & 0.451 \\
         \trix & 2 seconds & 3 seconds & 6 seconds & 49 seconds & 246 seconds & 0.409\\
         \flock & 8 seconds & 71 seconds & 644 seconds & 6,242 seconds & 31,333 seconds & 0.414\\
         \ours & 22 seconds & 22 seconds & 22 seconds & 24 seconds & 28 seconds & 0.504\\
        \bottomrule
    \end{tabular}
\end{table}

\paragraph{Multi-Seed Variance} Table~\ref{tb:seed} reports the zero-shot entity and relation prediction performance of \ours across three independent random seeds for parameter initialization. We report the mean and standard deviation of MRR averaged over 54 KGs. The results show that \ours exhibits low variability across random seeds for both entity and relation prediction.

\paragraph{Runtime by Varying Numbers of Queries} Table~\ref{tb:nq} shows how inference time varies with the number of queries on YAGO3-10. The runtime of query-specific methods increases approximately linearly with the number of queries, whereas \ours remains nearly constant. For a small number of queries, the query-specific methods do not exhibit a perfect linear trend, as all queries can be processed within a single batch. As the number of queries increases, the increasing trend becomes linear. The linearity occurs because these methods require a separate forward pass over the entire KG for each query. In contrast, \ours requires only one-time query-independent computation over the KG, followed by lightweight per-query scoring. Note that the reported runtime of \ours includes 32 Monte Carlo samples, whereas those of \trix and \ultra use a single inference run. With a single Monte Carlo sample, \ours processes one query in 1 second and 5,000 queries in only 4 seconds, matching \ultra's runtime for a single query while scaling substantially better.

\paragraph{Comparison with KGE Optimization} We train a KGE model using the same scoring function as \ours for $K=12$ epochs on the training split of each of the 13 transductive KGs. Table~\ref{tb:kge_comparison} compares its performance against \ours with 12 layers, which is evaluated in a zero-shot manner. \ours substantially outperforms the KGE model. Although the messages of \ours are derived from KGE gradients, each layer of \ours goes beyond one iteration of KGE training by processing the aggregated messages through learned update functions.
\begin{table}[ht]
    \centering
    \caption{Comparison between KGE optimization for 12 epochs and zero-shot inference of \ours with 12 layers on the 13 transductive KGs. Ent. and Rel. denote entity and relation prediction MRRs, respectively.}
    \label{tb:kge_comparison}
    \begin{tabular}{lcccc}
        \toprule
        & \multicolumn{2}{c}{KGE}
        & \multicolumn{2}{c}{\ours} \\
        \cmidrule(lr){2-3}\cmidrule(lr){4-5}
         & Ent. & Rel. & Ent. & Rel. \\
        \midrule
        NELL995        & 0.022 & 0.101 & \textbf{0.525} & \textbf{0.821} \\
        NELL23k        & 0.032 & 0.232 & \textbf{0.266} & \textbf{0.877} \\
        WDsinger       & 0.053 & 0.147 & \textbf{0.400} & \textbf{0.855} \\
        ConceptNet100k & 0.008 & 0.261 & \textbf{0.282} & \textbf{0.851} \\
        CoDEx-S        & 0.038 & 0.664 & \textbf{0.386} & \textbf{0.984} \\
        CoDEx-L        & 0.029 & 0.466 & \textbf{0.309} & \textbf{0.960} \\
        YAGO3-10       & 0.011 & 0.302 & \textbf{0.504} & \textbf{0.968} \\
        AristoV4       & 0.007 & 0.033 & \textbf{0.222} & \textbf{0.481} \\
        DBpedia100k    & 0.011 & 0.051 & \textbf{0.371} & \textbf{0.893} \\
        Hetionet       & 0.031 & 0.402 & \textbf{0.182} & \textbf{0.959} \\
        FB15K237(10)   & 0.018 & 0.152 & \textbf{0.261} & \textbf{0.939} \\
        FB15K237(20)   & 0.016 & 0.105 & \textbf{0.280} & \textbf{0.959} \\
        FB15K237(50)   & 0.016 & 0.151 & \textbf{0.322} & \textbf{0.974} \\
        \midrule
        Average        & 0.022 & 0.236 & \textbf{0.331} & \textbf{0.886} \\
        \bottomrule
    \end{tabular}
\end{table}

\end{document}